\documentclass{article} 
\usepackage{iclr2027_conference,times}

\usepackage{amsmath,amsfonts,bm}

\def\eqref#1{equation~\ref{#1}}

\def\1{\bm{1}}

\DeclareMathAlphabet{\mathsfit}{\encodingdefault}{\sfdefault}{m}{sl}
\SetMathAlphabet{\mathsfit}{bold}{\encodingdefault}{\sfdefault}{bx}{n}

\usepackage{hyperref}
\usepackage{graphicx}
\usepackage{booktabs}
\usepackage{caption}
\usepackage{multirow}
\usepackage{colortbl}
\usepackage[ruled,vlined,linesnumbered]{algorithm2e}
\usepackage{mathtools}
\usepackage{wrapfig}

\definecolor{cornellred}{rgb}{0.7, 0.11, 0.11}
\definecolor{cadmiumgreen}{rgb}{0.0, 0.42, 0.24}
\definecolor{generationorgnge}{HTML}{C04F15}
\definecolor{encoderblue}{HTML}{4E95D9}

\hypersetup{
  linkcolor = cornellred,
  citecolor  = cadmiumgreen,
  colorlinks = true
}

\title{Learning Spatial-Pyramid Visual Representations for Autoregressive Image Generation}

\author{
\textbf{Jinhua Zhang$^{1}$\quad Leheng Zhang$^{1}$\quad
Wei Long$^{1}$}\\
\textbf{ Zihong Zhang$^{1}$\quad Xinchun Ji$^{2}$\quad Xun Jiang$^{3}$\quad
Shuhang Gu$^{1}$}\thanks{Corresponding author. \hfill
\textbf{Project page:} {\scriptsize\url{https://nuanbaobao.github.io/SP-AR}}}\\
$^{1}$University of Electronic Science and Technology of China\\
$^{2}$Chinese Academy of Sciences\quad $^{3}$Tongji University
}

\iclrfinalcopy 
\begin{document}

\maketitle

\begin{abstract}
\vspace{-0.05in}
Autoregressive image generation relies on two coupled components:
visual token representation and token distribution modeling.
Many existing tokenizers preserve spatial correspondence through single-scale grids or aggregate global information with flat sequences, leaving the organization of tokens across spatial granularities largely unexplored.
Although end-to-end training aligns representation learning with
generation objectives, it does not by itself determine how hierarchical
visual information should be organized for conditional prediction.
We introduce a \emph{\textbf{spatial-pyramid 1D visual representation}} that organizes
global tokens and regional tokens at multiple spatial granularities within
a single 1D sequence.
The corresponding context model generates global tokens causally and
predicts each regional level in parallel, conditioned on all coarser
groups, yielding a global-to-local factorization.
This factorization retains all latent tokens while reducing sequential
decoding depth compared with token-wise prediction.
We jointly optimize the tokenizer and context model so that the learned
representation adapts to the proposed factorization.
With distribution-alignment post-training and classifier-free guidance, our large model achieves a gFID of \textbf{\small{1.21}} on ImageNet at 256$\times$256 resolution using 19 sequential decoding steps.

\end{abstract}
\begin{figure*}[ht!]
\vspace{-0.15in}
\centering
\includegraphics[width=\linewidth]{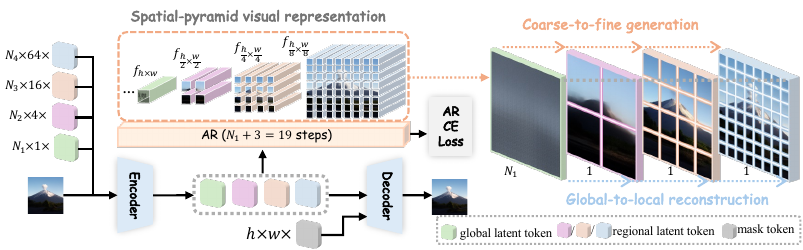}
\caption{
\textbf{Spatial-pyramid 1D visual representation for reconstruction
and autoregressive generation.}
The encoder extracts one global group and three progressively
finer regional groups, with $N_s$ tokens per cell.
The decoder reconstructs images from these groups and mask tokens.
The AR model generates global tokens causally and each regional
level in parallel, conditioned on all coarser groups.
The right-hand stages illustrate global-to-local reconstruction
from encoded prefixes and coarse-to-fine generation from sampled prefixes.
This schedule requires $N_1+3$ sequential steps.
}
\vspace{-0.15in}
\label{fig:motivation}
\end{figure*}
\vspace{-0.04in}
\section{Introduction}
\vspace{-0.04in}
\label{sec:intro}
Autoregressive (AR) image generation models extend the next-token
prediction paradigm from language to visual data and have recently
achieved strong generative performance
~\citep{van2017vqvae,esser2021taming,yu2021vector,lee2022autoregressive,chang2022maskgit,
sun2024llamagen,li2024mar,tian2024visual}.
At the core of these models are two tightly coupled design choices:
\emph{\textbf{how image content is represented as visual tokens
and how their joint distribution is modeled.}}
The representation determines what each token encodes and how visual
information is organized, whereas the context model determines how the
joint distribution of these tokens is factorized into conditional
predictions.
Because the former defines the variables to be predicted and the latter
defines their dependency structure, the two components should be designed
in concert.

Historically, AR image generators have predominantly adopted a
\emph{\textbf{two-stage pipeline}}, which remains common in recent work
~\citep{weber2024maskbit,ren2025beyond,pang2025randar,li2025autoregressive,ai2026bitdance}.
In this paradigm, a tokenizer is first trained to encode images into
latent tokens, typically under a reconstruction-oriented objective, and
a separately optimized context model then predicts these tokens through
raster-scan autoregression~\citep{esser2021taming}, iterative masked
prediction~\citep{chang2022maskgit}, or other prediction strategies
~\citep{huang2025nfig,han2026generative,pang2026next}.
Although modular and effective, this separation causes the learned token
space to be optimized primarily for reconstruction rather than for the
conditional distributions required by generation.
Within this two-stage paradigm, \emph{\textbf{grid-based 2D tokenizers}}
~\citep{lee2022autoregressive}
retain explicit spatial correspondence through downsampled latent grids,
but their token count remains tied to image resolution and a fixed spatial
granularity.
\emph{\textbf{Sequence-based 1D tokenizers}}
~\citep{yu2024image,xiong2025gigatok,miwa2025one,wen2025principal,fu2026improving,
chi2026balancing,qu2026semantic}
instead use learnable latent tokens without fixed spatial layouts, yet
their flat organization does not explicitly associate tokens with image
regions or spatial granularities.
More structured organizations~\citep{tian2024visual,zheng2025hita,zhang2026restok} further
demonstrate the benefit of hierarchical
token structures, but the underlying two-stage optimization still leaves
the representation space disconnected from the conditional distributions
modeled by the context model.

Recent \emph{\textbf{end-to-end approaches}} instead jointly optimize the tokenizer and
the context model
~\citep{chu2026end,lin2026gear,zheng2026autoregressive,jiang2026differentiable},
allowing generator-derived supervision to update the tokenizer
~\citep{wu2025towards,duggal2026end,zheng2026genfirst}
and thereby reducing the objective mismatch between reconstruction and
generation.
This objective alignment, however, does not determine how image-wide and
regional information should be organized across spatial granularities or
how the resulting token dependencies should be factorized for
conditional prediction.
Without an explicit hierarchy, the learned token space may remain weakly structured,
leaving the context model to infer global,
regional, and cross-granularity relationships implicitly.
Moreover, token-wise autoregression still requires $N$ sequential
decoding steps to generate an $N$-token representation~\citep{sun2024llamagen,yu2025randomized}.
Thus, beyond joint optimization, the central challenge is to co-design a
hierarchical representation that exposes complementary variables across
spatial granularities and a matching context model that exploits this
structure through an appropriate conditional factorization.
We therefore introduce an end-to-end AR framework that
couples a \emph{\textbf{spatial-pyramid 1D visual representation with a
matching global-to-local context model}}.
The representation organizes one group of $N_1$ global tokens and three
levels of regional tokens within a single 1D latent sequence.
The global tokens capture image-wide content, whereas the regional
tokens represent patterns at progressively finer spatial granularities.
Within each regional level, tokens are assigned to individual cells of
a nested image partition
(Figure~\ref{fig:motivation}).
The same spatial pyramid induces a global-to-local factorization of the
token distribution.
The context model first generates the global tokens causally, capturing
their mutual dependencies and establishing shared image-wide context.
It then predicts all tokens within each regional level in parallel,
conditioned on the global tokens and all coarser regional levels.
We jointly optimize the tokenizer and the context model under this
factorization, allowing the representation to adapt directly to the
conditional structure it must support.

Our main contributions are summarized as: 
\textbf{(i)} We introduce a spatial-pyramid 1D visual representation that assigns complementary
roles to global tokens and regional tokens across multiple spatial granularities.
\textbf{(ii)} We develop a matching end-to-end context model that generates global tokens causally
and predicts each regional level in parallel, conditioned on all coarser groups.
\textbf{(iii)} On ImageNet at 256$\times$256 resolution, our method achieves a gFID of
\textbf{1.21} using 19 sequential decoding steps.
Controlled comparisons support the hierarchical formulation, while
token-group interventions reveal the complementary roles of global
and regional tokens.
\vspace{-0.05in}
\section{Related Work}
\vspace{-0.05in}
\label{sec:related_work}
\textbf{Visual token representation learning.}
Visual tokenization determines how visual information is organized in
the latent space for generation~\citep{srivastava2026dpar}.
Early grid-based tokenizers~\citep{van2017vqvae,esser2021taming,yu2023language,yu2026autoregressive}
represent images as spatial grids of discrete codes, preserving explicit
correspondence between token positions and image regions.
Sequence-based tokenizers, such as TiTok~\citep{yu2024image},
FlexTok~\citep{bachmann2025flextok}, and SpectralAR
~\citep{huang2025spectralar}, replace fixed spatial layouts with
compact or adaptive token sequences.
Beyond flat sequences, hierarchical approaches introduce explicit
multi-scale organizations, including multi-scale token maps with
scale-causal attention~\citep{chen2025hieratok}, next-scale prediction
~\citep{tian2024visual,zhang2026mvar}, and holistic-to-local representations
~\citep{zheng2025hita}.
These approaches demonstrate the benefits of hierarchical token organization and structured prediction. However, jointly learning spatially assigned 1D tokens and their corresponding autoregressive factorization remains less explored.
In contrast, our spatial-pyramid 1D representation jointly defines token
roles and prediction groups through nested spatial partitions.

\textbf{Structured token modeling.}
The organization of visual tokens determines how their joint distribution
is factorized and which dependencies are modeled sequentially or in
parallel~\citep{liu2024customize,wang2025parallelized}.
Existing models explore prediction strategies, including causal next-token
prediction in LlamaGen~\citep{sun2024llamagen}, masked iterative refinement in
MaskGIT~\citep{chang2022maskgit}, and next-scale prediction in VAR~\citep{tian2024visual}.
Hi-MAR~\citep{zheng2025hierarchical} uses low-resolution hidden states to guide
masked prediction on a finer token grid.
ResTok~\citep{zhang2026restok} learns a 1D residual hierarchy and, after a short
causal prefix, predicts each remaining level in parallel.
Other structured formulations extend hierarchical prediction to continuous
latent spaces through flow matching~\citep{ren2024flowar}, frequency ordering~\citep{yu2025frequency},
or adaptive token allocation~\citep{wang2025next}.
GtR~\citep{yan2026generation} uses a training-free checkerboard
schedule for MAR~\citep{li2024mar}, establishing context before parallel completion.
Different from scale-based or residual-level grouping, our prediction
groups are defined by nested spatial assignments, enabling causal global
generation and parallel regional prediction conditioned on coarser
groups.

\textbf{End-to-end generation-aware training.}
Beyond representation and factorization design, recent work investigates
how to align tokenizer optimization with generation objectives.
Joint optimization has been explored in latent diffusion
~\citep{duggal2026end}, generative compression
~\citep{jiang2026differentiable}, generative image super-resolution~\citep{li2026texture}, 
and AR image generation~\citep{tang2026bar,wu2026nativetok}.
For AR generation, EOSTok~\citep{chu2026end}, GEAR
~\citep{lin2026gear}, and Prologue~\citep{zheng2026autoregressive}
explore different forms of generation-aware tokenizer optimization,
allowing representations to better align with downstream generation.
While these methods reduce the objective mismatch between representation
learning and generation, how to organize the learned token space remains
an open design question.
Different from these approaches, we jointly optimize the tokenizer and
context model so that the spatial-pyramid 1D representation adapts to its
global-to-local factorization.
\begin{figure*}[t!]
\centering
\includegraphics[width=\linewidth]{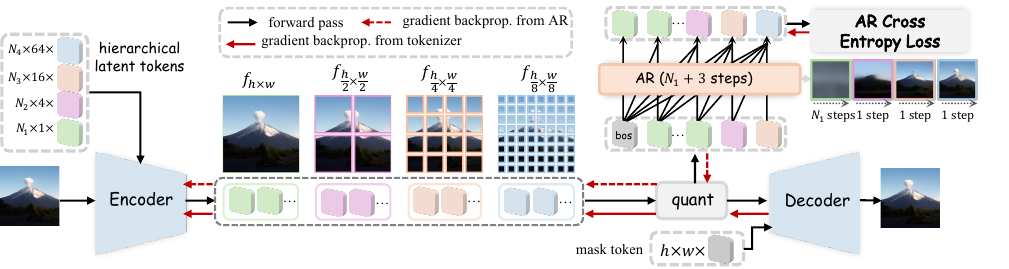}
\caption{
\textbf{Overall framework for end-to-end autoregressive
image generation with spatial-pyramid 1D representations.}
The encoder produces global tokens and three progressively
finer levels of region-specific tokens, which are quantized and
concatenated into a single sequence.
The AR model generates global tokens autoregressively,
then predicts each regional level in parallel, conditioned on the
global tokens and all coarser regional levels.
The decoder reconstructs the image from all quantized
tokens using $h\times w$ learned mask tokens.
}
\vspace{-1em}
\label{fig:framework}
\end{figure*}
\section{Preliminaries}
\label{sec:preliminaries}
We briefly review flat 1D tokenization, token-wise AR
modeling, and their end-to-end training objective.
This formulation serves as the baseline denoted
\textit{Vanilla} in the experiments.

\textbf{Tokenization.}
Given an image $\bm x$, a patch embedding layer maps its
$h\times w$ patch grid to
$\bm p=P(\bm x)=(\bm p_1,\ldots,\bm p_{hw})\in\mathbb R^{hw\times d}$~\citep{dosovitskiy2020image}.
The encoder $E_\phi$ processes this patch sequence together with
$N$ learned flat latent inputs $\bm L^{\mathrm{flat}}=(\bm\ell_1,\ldots,\bm\ell_N)$:
\begin{equation}
    [\bm p';\bm f^{\mathrm{flat}}]
    =E_\phi([\bm p;\bm L^{\mathrm{flat}}]),
    \qquad
    \bm f^{\mathrm{flat}}
    =\left(
        \bm f_{h\times w,1},\ldots,\bm f_{h\times w,N}
    \right).
    \label{eq:flat_tokenizer_encoder}
\end{equation}
Only the outputs at latent-token positions are retained as the
continuous representation $\bm f^{\mathrm{flat}}$.
Here, $\bm f_{a\times b,i}$ denotes the $i$-th latent feature
assigned to an $a\times b$ region of the patch grid.
The spatial subscript specifies its assigned support, not its
tensor shape.
For flat tokenization, $a=h$ and $b=w$, so latent tokens have
full-image spatial support without predefined regional assignments.

A vector quantizer $Q$ next maps each feature to a hard code index
$u_i$ and a quantized feature $\bm f_i^q$~\citep{esser2021taming,yu2023magvit,lin2026ifsq}.
The indices form $\bm u=(u_1,\ldots,u_N)$, while the quantized
features form the decoder input $\bm f^{q,\mathrm{flat}}=(\bm f_1^q,\ldots,\bm
f_N^q)$.
For reconstruction, the decoder also receives $\bm m=(\bm m_1,\ldots,\bm m_{hw})$, with a separate learned mask token for each patch position.
Quantization and reconstruction are thus written as
\begin{equation}
    (u_i,\bm f_i^q)=Q\!\left(\bm f_{h\times w,i}\right),
    \qquad
    \widehat{\bm x}_{\mathrm{flat}}
    =D_\psi\!\left([\bm f^{q,\mathrm{flat}};\bm m]\right).
    \label{eq:flat_tokenizer_reconstruction}
\end{equation}
\textbf{Factorization.}
Under a token-wise AR factorization, the generator predicts
these indices conditioned on an optional class label $y$:
\begin{equation}
    p_\theta(\bm u\mid y)
    =\prod_{i=1}^{N}
    p_\theta\!\left(u_i\mid\bm u_{<i},y\right).
    \label{eq:flat_token_likelihood}
\end{equation}
Here, $\bm u_{<i}=(u_1,\ldots,u_{i-1})$ denotes the prefix
preceding $u_i$.
Shifted teacher forcing evaluates the next-token losses in
parallel during training.
Inference under this factorization requires $N$ sequential
decoding steps because each prediction depends on previously sampled
indices $\bm u_{<i}$.

To let AR supervision update the tokenizer, end-to-end
training introduces a differentiable context path through discrete code selection.
A probability-based straight-through estimator (STE) provides
this path from the AR loss to the encoder~\citep{jang2017categorical,yin2019understanding,shi2025scalable}.
For each normalized encoder feature $\bar{\bm f}_i$, its
similarities to the normalized codebook vectors
$\{\bar{\bm e}_k\}_{k=1}^{K}$ define the soft assignment
$\pi_{ik}=\operatorname{softmax}_{k}\!\left(
\bar{\bm f}_i^\top\bar{\bm e}_k/\tau\right)$.
The softmax runs over the $K$ codebook entries, with temperature
$\tau$.
The most probable entry determines the hard assignment
$h_{ik}=\mathbf 1[k=k_i^\star]$, where
$k_i^\star=\arg\max_r\pi_{ir}$.
Combining the hard and soft assignments yields a straight-through
assignment and a differentiable AR context embedding:
\begin{equation}
    \widetilde{\bm h}_i
    =\bm\pi_i+\operatorname{sg}(\bm h_i-\bm\pi_i),
    \qquad
    \bm v_i^{\mathrm{AR}}
    =\sum_{k=1}^{K}\widetilde h_{ik}\bm v_k.
    \label{eq:ste_quantized_embeddings}
\end{equation}
Here, $\operatorname{sg}(\cdot)$ denotes stop-gradient, and
$\{\bm v_k\}_{k=1}^{K}$ is the AR embedding table.
The forward pass uses $\widetilde{\bm h}_i=\bm h_i$, so the
context and detached target share the same hard index $u_i=k_i^\star$.
During backpropagation, gradients flow through the context
embedding and $\bm\pi_i$ to the encoder, while the target remains detached.
This gradient path enables joint optimization of the tokenizer and
AR generator:
\begin{equation}
    \mathcal L_{\mathrm{E2E}}^{\mathrm{flat}}
    =\underbrace{\lambda_{2}\mathcal L_{2}
    +\lambda_{\mathrm{perc}}\mathcal L_{\mathrm{LPIPS}}
    +\lambda_{\mathrm{VQ}}\mathcal L_{\mathrm{VQ}}
    +\lambda_{G}\mathcal L_{\mathrm{GAN}}^{G}
    }_{\mathcal L_{\mathrm{rec}}}
    +\lambda_{\mathrm{AR}}\mathcal L_{\mathrm{AR}}^{\mathrm{flat}}.
    \label{eq:flat_e2e_loss}
\end{equation}
Here, $\mathcal L_{\mathrm{rec}}$ collects the tokenizer
losses.
$\mathcal L_{2}$ and $\mathcal L_{\mathrm{LPIPS}}$ denote the pixel and perceptual
losses~\citep{zhang2018unreasonable}, respectively.
$\mathcal L_{\mathrm{VQ}}$,
$\mathcal L_{\mathrm{GAN}}^{G}$, and
$\mathcal L_{\mathrm{AR}}^{\mathrm{flat}}$ denote the vector-quantization,
generator adversarial, and cross-entropy losses, respectively.
Each $\lambda$ coefficient controls the relative contribution
of its associated loss.
Joint optimization adapts the flat representation to the
generative objective without introducing explicit regional assignments.
\section{Method}
\label{sec:method}
We extend the flat 1D baseline with a spatial-pyramid representation
that assigns global and regional tokens complementary spatial roles
(Figure~\ref{fig:framework}).
Inspired by image pyramids~\citep{burt1987laplacian}, we use
nested spatial partitions to specify these tokens' assigned regions and
granularities.
We use these assignments to define prediction groups and
their global-to-local conditioning order.
Global tokens are generated causally, whereas each regional
level is predicted in parallel conditioned on all coarser groups.
The following subsections describe the tokenizer
(Section~\ref{sec:hierarchical_representation}), AR model
(Section~\ref{sec:global_to_local_training}), and joint training and inference
(Section~\ref{sec:end_to_end_objective}).
\begin{figure*}[t!]
\centering
\includegraphics[width=\linewidth]{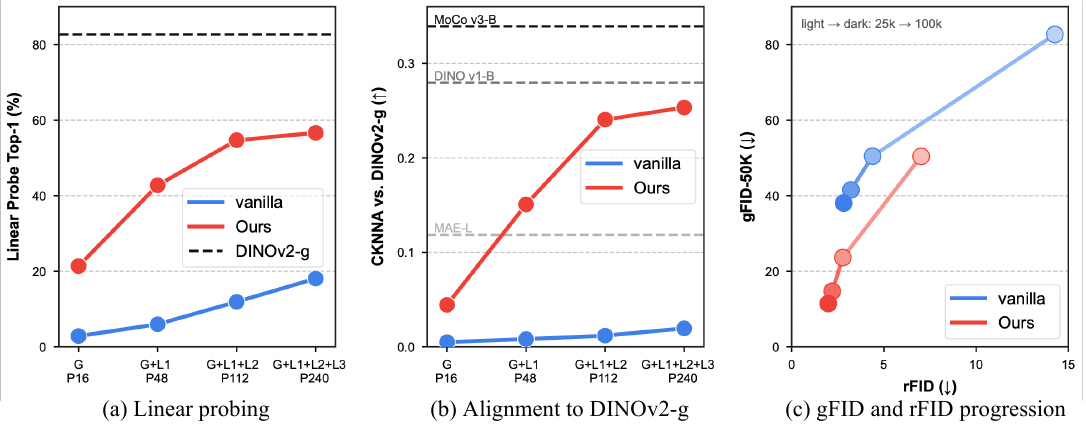}
  \caption{
    \textbf{Decoder-feature diagnostics and image-quality trajectories.}
    Panels (a) and (b) compare Ours with Vanilla using
    ImageNet linear-probe accuracy and CKNNA against DINOv2-g, respectively.
    Budgets of 16, 48, 112, and 240 tokens use cumulative
    global-to-regional prefixes for Ours and equal-length prefixes for Vanilla.
    Both analyses use third-decoder-block features from the
    100K-step checkpoints, and dashed lines in (b) mark external encoders.
    Panel (c) traces rFID and gFID from 25K to 100K
    training steps, with darker markers indicating later checkpoints.
  }
\label{fig:ours_vs_vanilla_triptych}
\end{figure*}

\subsection{Spatial-Pyramid Hierarchical 1D Representation}
\label{sec:hierarchical_representation}
For 256$\times$256 image generation, the input is embedded as an
$h\times w$ patch grid.
We divide this grid into four nested levels with 1$\times$1,
2$\times$2, 4$\times$4, and 8$\times$8 cells.
The 1$\times$1 level contains the global tokens, while
the remaining levels contain regional tokens assigned to progressively finer cells.
At level $s$, the grid contains $C_s=4^{s-1}$ non-overlapping
cells, each covering a $h/2^{s-1}\times w/2^{s-1}$ region.
Each cell $c$ receives $N_s$ learned latent inputs $\bm
L_c^{(s)}=(\bm\ell_{c,1}^{(s)},\ldots,\bm\ell_{c,N_s}^{(s)})$.
Concatenating these inputs across cells forms
$\bm L^{(s)}$, containing $C_sN_s$ tokens at level $s$.
Thus, $N_s$ counts tokens per cell, giving level totals of
$N_1$, $4N_2$, $16N_3$, and $64N_4$, respectively.
The partitions form a quadtree, so each regional cell has
a unique ancestor at every coarser level.

The encoder jointly processes the patches and all grouped latent
inputs in a single pass:
\begin{equation}
    [\bm p';\bm f^{(1)};\bm f^{(2)};\bm f^{(3)};\bm f^{(4)}]
    =
    E_\phi\!\left(
        [\bm p;\bm L^{(1)};\bm L^{(2)};\bm L^{(3)};\bm L^{(4)}]
    \right).
    \label{eq:hierarchical_tokenizer_encoder}
\end{equation}
As in Eq.~(\ref{eq:flat_tokenizer_encoder}), only latent-position
outputs are retained.
At level $s$, the retained features form $\bm f^{(s)}$, with $\bm
f_{c,j}^{(s)}$ indexing cell $c=1,\ldots,C_s$ and query $j=1,\ldots,N_s$.
Quantization produces $(z_{c,j}^{(s)},\bm f_{c,j}^{q,(s)})=Q(\bm
f_{c,j}^{(s)})$, and the quantized features are collected as $\bm f^{q,(s)}$ for
decoding.
A spatial mask (Appendix~\ref{sec:attention_masks}) restricts each latent token's direct patch access
to its assigned cell.

The resulting code indices are ordered first by level, from global
to local.
Within each regional level, cells follow parent-major
order, with raster ordering of parents and their children, followed by
query index $j$.
Let $\bm z^{(s)}$ denote the resulting sequence at level $s$,
and let $\bm z^{(<s)}=[\bm z^{(1)};\ldots;\bm z^{(s-1)}]$ denote its complete
coarser prefix.
The complete hierarchical representation is
\begin{equation}
    \bm z=[\bm z^{(1)};\bm z^{(2)};\bm z^{(3)};\bm z^{(4)}],
    \qquad
    |\bm z|=N_1+4N_2+16N_3+64N_4.
    \label{eq:hierarchical_sequence}
\end{equation}
The decoder receives all four quantized feature groups together with the patch-position mask 
tokens $\bm m$. 
Each mask token attends directly to all global tokens and to the regional tokens whose 
assigned cells contain its patch. 
Mask tokens also interact bidirectionally during reconstruction. 
The decoder reconstructs the image as follows. 
\begin{equation}
    \widehat{\bm x}
    =
    D_\psi\!\left(
        [\bm f^{q,(1)};\bm f^{q,(2)};
         \bm f^{q,(3)};\bm f^{q,(4)};\bm m]
    \right).
    \label{eq:hierarchical_reconstruction}
\end{equation}
Joint decoding combines image-wide context with regional features
at each output position.

\begin{figure*}[t!]
\centering
\includegraphics[width=\linewidth]{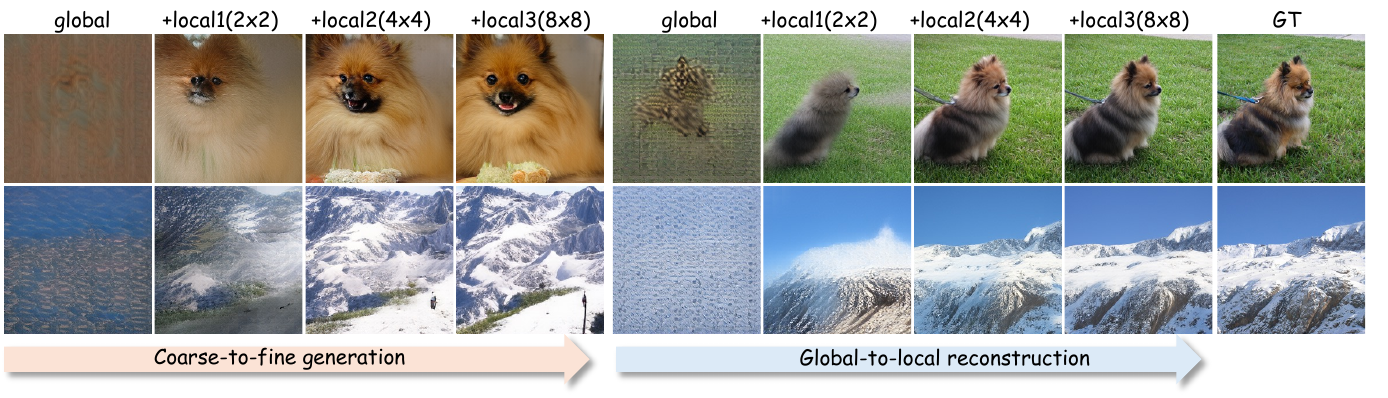}
\caption{
\textbf{Coarse-to-fine generation and global-to-local reconstruction.}
Each image is decoded from the cumulative prefix indicated above
its column.
The local-group labels denote the three progressively
finer regional levels of the spatial-pyramid representation.
The left and right panels visualize generation from
\textcolor{generationorgnge}{sampled} prefixes and reconstruction from
\textcolor{encoderblue}{encoded} prefixes, respectively.
}
\label{fig:global_local_generation_process}
\end{figure*}

\subsection{Global-to-Local Autoregressive Modeling}
\label{sec:global_to_local_training}

We model the spatial-pyramid 1D sequence using token-wise
prediction for global tokens and group-wise prediction for regional levels.
A causal factorization models dependencies among global
tokens as they establish the shared image-wide context for regional prediction.
Each regional level is then predicted in parallel,
conditioned on the global tokens and all coarser regional levels.
For a regional level $s>1$, let $z_i^{(s)}$ denote the
$i$-th code in the fixed ordering of $\bm z^{(s)}$.
The resulting likelihood is
\begin{align}
    p_\theta(\bm z\mid y)
    ={}&
    \left[
        \prod_{j=1}^{N_1}
        p_\theta\!\left(
            z_j^{(1)}\mid\bm z_{<j}^{(1)},y
        \right)
    \right]
    \prod_{s=2}^{4}
    p_\theta\!\left(
        \bm z^{(s)}\mid\bm z^{(<s)},y
    \right),
    \label{eq:global_to_local_likelihood}
\end{align}
Each regional likelihood is the product of its token-wise
conditional probabilities given the same coarser prefix and class label.
This conditional independence is a modeling choice,
not a consequence of the spatial partition.
The prediction queries may interact through self-attention, but
cannot access current-level target codes.

Training preserves this conditioning structure through stage-wise
teacher forcing.
The global stage uses shifted encoded codes, whereas each
regional stage combines the encoded coarser prefix with learned prediction
queries.
\begin{equation}
\begin{aligned}
    \relax[y,z_1^{(1)},\ldots,z_{N_1-1}^{(1)}]
        &\longrightarrow
        [z_1^{(1)},z_2^{(1)},\ldots,z_{N_1}^{(1)}],
        s=1,\\
    [y,\bm z^{(<s)},\bm q_{\mathrm{AR}}^{(s)}]
        &\longrightarrow \bm z^{(s)},
        s\in\{2,3,4\}.
\end{aligned}
\label{eq:stagewise_teacher_forcing}
\end{equation}
In these inputs, code indices stand for their STE context
embeddings, and $y$ denotes the class-conditioned start embedding.
Rotary positional encoding distinguishes the $C_sN_s$ prediction slots within each regional level.
Prefix tokens cannot attend to the current queries, which attend
to the prefix and one another without receiving current-level targets.
Each training iteration uses four AR stage evaluations
that reuse the same encoder outputs, as summarized in
Algorithm~\ref{alg:stagewise_ar_training}.

The hierarchical AR objective averages cross-entropy
over all code positions, using each regional group's factorized likelihood:
\begin{equation}
    \mathcal L_{\mathrm{AR}}^{\mathrm{hier}}
    =
    -\frac{1}{\sum_{s=1}^{4}C_sN_s}
    \mathbb E_{(\bm x,y)\sim\mathcal D}
    \Bigg[
        \sum_{j=1}^{N_1}
        \log p_\theta\!\left(
            z_j^{(1)}\mid\bm z_{<j}^{(1)},y
        \right)
        +
        \sum_{s=2}^{4}
        \log p_\theta\!\left(
            \bm z^{(s)}\mid\bm z^{(<s)},y
        \right)
    \Bigg].
    \label{eq:hierarchical_ar_loss}
\end{equation}
The hard indices remain detached targets, while the STE embeddings
in Eq.~(\ref{eq:ste_quantized_embeddings}) make the visible prefix
differentiable.
The AR loss therefore updates both the generator and the tokenizer
through the context path.

\subsection{Joint Training and Inference}
\label{sec:end_to_end_objective}

For each training batch, a shared encoder--quantizer pass supplies
quantized reconstruction features, detached AR targets, and differentiable STE
context embeddings.
Joint optimization allows the representation to adapt to
the chosen global-to-local factorization through the differentiable context path.
The objective retains the baseline reconstruction loss
$\mathcal L_{\mathrm{rec}}$ in Eq.~(\ref{eq:flat_e2e_loss}) and replaces
its token-wise AR loss with $\mathcal L_{\mathrm{AR}}^{\mathrm{hier}}$
in Eq.~(\ref{eq:hierarchical_ar_loss}).
Following representation-alignment
methods~\citep{xiong2025gigatok,chu2026end,yao2025vavae,yu2024repa,wu2026representation,zheng2025vision},
we further add decoder-side semantic supervision from frozen DINOv2
ViT-L/14 features~\citep{oquab2023dinov2}.
The resulting hierarchical end-to-end objective is
\begin{equation}
    \mathcal L_{\mathrm{E2E}}^{\mathrm{hier}}
    =
    \mathcal L_{\mathrm{rec}}
    +\lambda_{\mathrm{AR}}\mathcal L_{\mathrm{AR}}^{\mathrm{hier}}
    +\lambda_{\mathrm{align}}\mathcal L_{\mathrm{align}}.
    \label{eq:complete_training_objective}
\end{equation}
Token-level cross-entropy does not directly match the distribution
of decoded images to that of real images.
After joint training, we therefore apply
distribution-alignment post-training, following recent
approaches~\citep{yang2026representation,zhang2026beyond,gao2026advfd,liu2026amortized}.
This separate stage updates only the AR generator while
keeping the tokenizer, including its decoder, frozen.
Appendices~\ref{subsec:decoder_alignment}
and~\ref{app:distribution_alignment} detail the decoder-side alignment loss
and the separate post-training objective, respectively.
Inference follows the same global-to-local conditioning order:
\begin{equation}
    \underbrace{
        z_1^{(1)}\rightarrow\cdots\rightarrow z_{N_1}^{(1)}
    }_{N_1\ \mathrm{global\ steps}}
    \rightarrow
    \underbrace{
        \bm z^{(2)}\rightarrow\bm z^{(3)}\rightarrow\bm z^{(4)}
    }_{3\ \mathrm{local\ steps}}.
    \label{eq:hierarchical_inference_schedule}
\end{equation}
The generator first samples global tokens causally with a
KV cache.
It then samples each regional level in one model evaluation,
conditioned on the generated global tokens and all coarser regional levels.
After all groups have been sampled, their quantized features are
passed to the decoder to reconstruct the image.
For a matched token budget $N=N_1+4N_2+16N_3+64N_4$,
this schedule requires $N_1+3$ sequential decoding steps,
compared with $N$ for the flat baseline.
\begin{figure}[t]
    \centering
    \includegraphics[width=\linewidth]{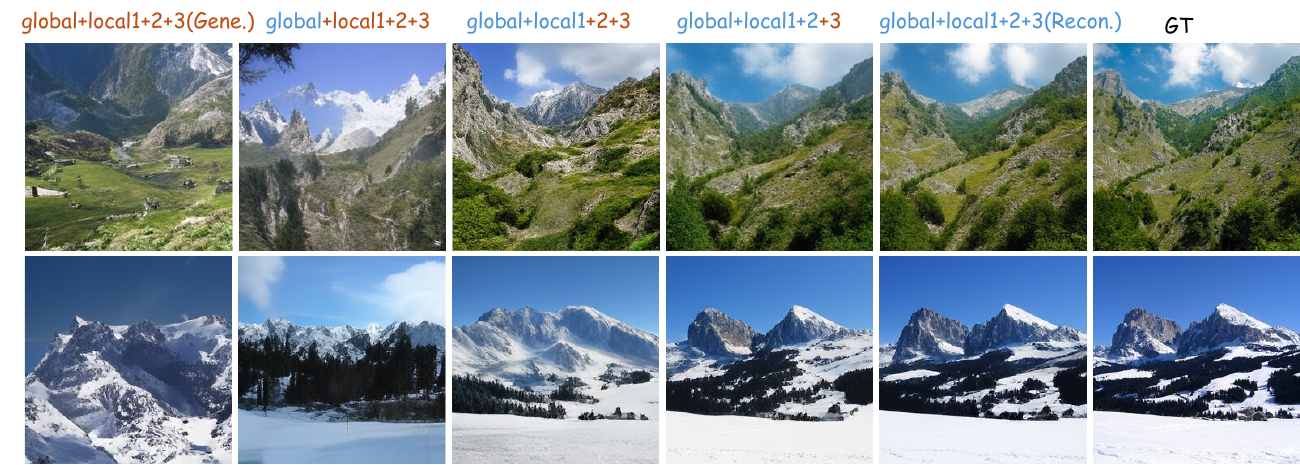}
    \caption{
    \textbf{Progressive replacement with reference-encoded
    token groups.}
    \textcolor{encoderblue}{Blue} and
    \textcolor{generationorgnge}{orange} labels denote reference-encoded and
    AR-sampled token groups, respectively.
    Starting from an all-sampled sequence, we replace the
    global group and then successively finer regional levels with their
    reference-encoded counterparts.
    Unreplaced groups retain their originally sampled codes,
    and the last two columns show the all-encoded reconstruction and the
    reference image.
    }
    \label{fig:prefix}
\end{figure}
\section{Experiments}
\label{sec:exp}
\subsection{Experimental Setup}
\label{sec:experimental_setup}
\textbf{Implementation details.}
We evaluate class-conditional generation on ImageNet at 256$\times$256 by default and
extend Ours-B to 512$\times$512.
Unless otherwise specified, the tokenizer uses a codebook of $K=16{,}384$ entries,
each with 64 dimensions.
The default per-cell allocation
$(N_1,N_2,N_3,N_4)$=$(16,8,4,2)$ yields $N$=$240$ tokens across the
1$\times$1, 2$\times$2, 4$\times$4, and 8$\times$8 levels.
The Base (B) and Large (L) configurations share the same
encoder architecture, with a larger decoder and AR generator in L.
For the main experiments, we jointly train each configuration
for 150 epochs with AdamW~\citep{loshchilov2018decoupled}, a batch size of 256, and BF16 precision.
We then apply one epoch of distribution-alignment
post-training~\citep{zhang2026beyond} to the AR generator while keeping the tokenizer frozen
(Appendix~\ref{app:distribution_alignment}).
Unless otherwise specified, controlled analyses in
Sections~\ref{sec:analysis} and~\ref{sec:ablation} use models
of the same size as Ours-B, trained end-to-end for 100K optimization
steps with a batch size of 128.
Architecture, optimization, and attention-mask details are
provided in Appendices~\ref{sec:more_detail} and~\ref{sec:attention_masks}.

\textbf{Evaluation metrics.}
We assess reconstruction quality using reconstruction
Fr\'echet Inception Distance (rFID)~\citep{heusel2017gans},
LPIPS~\citep{zhang2018unreasonable}, PSNR, and SSIM.
Generation quality is evaluated using generation FID (gFID)
and Inception Score (IS)~\citep{salimans2016improved}, both computed over
50,000 generated samples.
ImageNet linear-probe accuracy measures decoder-feature
separability, while CKNNA~\citep{huh2024platonic} measures neighborhood
agreement with DINOv2-g (Appendix~\ref{sec:representation_analysis}).
Detailed protocols for these metrics are provided in
Appendix~\ref{sec:evaluation_details}.

\subsection{Hierarchical Representation Analysis}
\label{sec:analysis}
\begingroup
\setlength{\intextsep}{3pt}
\setlength{\columnsep}{8pt}
\begin{wraptable}{R}{0.52\textwidth}
  \centering
  \small
  \captionsetup{skip=3pt}
  \caption{
  \textbf{Flat 1D (Vanilla) and spatial-pyramid (Ours)
  tokenization under matched end-to-end training.}
  Throughput is reported in samples per second for sampling and
  decoding at batch size 16.
  }
  \label{tab:training_ablation}

  \setlength{\tabcolsep}{2.5pt}
  \renewcommand{\arraystretch}{1.02}
  \scriptsize
  \resizebox{\linewidth}{!}{%
  \begin{tabular}{@{}l *{6}{r}@{}}
    \toprule
    \textbf{Method}
      & \textbf{rFID}$\downarrow$
      & \textbf{LPIPS}$\downarrow$
      & \textbf{PSNR}$\uparrow$
      & \textbf{SSIM}$\uparrow$
      & \textbf{gFID}$\downarrow$
      & \textbf{Thro.$\uparrow$} \\
    \midrule
    Vanilla
      & 4.82 & 0.35 & 18.14 & 0.37 & 38.06 & 4.43\\
    \rowcolor{cadmiumgreen!12}
    Ours
      & \textbf{2.63}
      & \textbf{0.24}
      & \textbf{20.31}
      & \textbf{0.58}
      & \textbf{27.10}
      & \textbf{49.57}\\
    \bottomrule
  \end{tabular}%
  }
\end{wraptable}
Table~\ref{tab:training_ablation} compares our spatial-pyramid
model with the flat 1D baseline (\textit{Vanilla}) under matched end-to-end training.
Our model lowers rFID from 4.82 to 2.63 and gFID
from 38.06 to 27.10.
At batch size 16, sampling and decoding throughput
increases from 4.43 to 49.57 samples/s, a measured 11$\times$ gain.
These gains support the joint design of the representation and
AR factorization.
Figure~\ref{fig:ours_vs_vanilla_triptych}(a,b) complements
this comparison with decoder-feature diagnostics at matched budgets of
16, 48, 112, and 240 tokens.
Cumulative hierarchical prefixes yield higher linear-probe
accuracy and CKNNA than equal-length Vanilla prefixes.
Panel (c) also shows lower rFID and gFID at each evaluated
checkpoint.
Progressive decoding shows how regional levels refine the
global representation (Figure~\ref{fig:global_local_generation_process}).
Extending sampled prefixes adds structure and detail, while
extending reference-encoded prefixes brings reconstructions closer to
the original image.
To examine each group's role, we progressively replace sampled
groups with their reference-encoded counterparts, from global to finer
regional levels (Figure~\ref{fig:prefix}).
Replacing global tokens changes composition, while subsequent
regional replacements restore reference-specific structure and texture.
These observations support complementary global and regional
roles, but do not imply complete information separation or strictly
local effective receptive fields.
\par
\endgroup
\begin{wrapfigure}[17]{r}{0.46\textwidth}
    \centering
    \includegraphics[width=\linewidth]{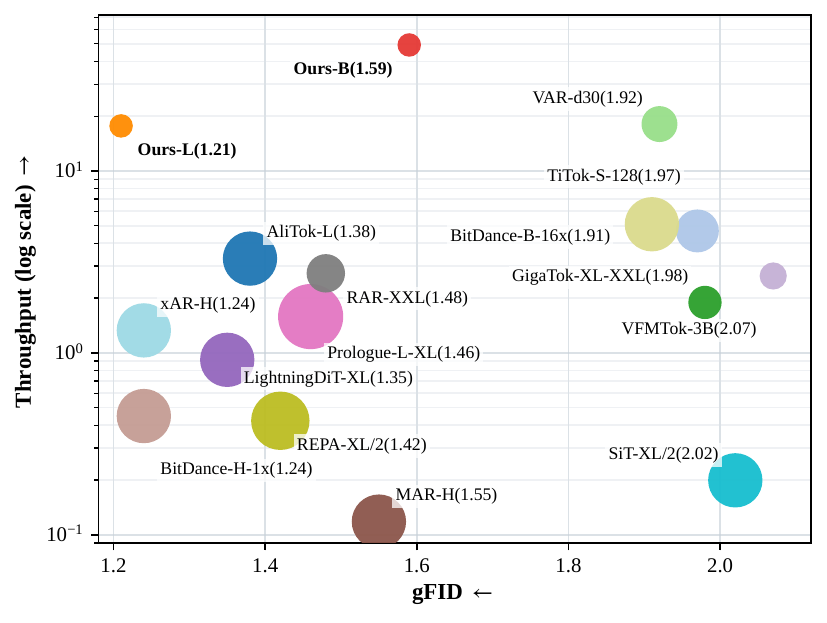}
    \vspace{-0.25in}
    \caption{
    \textbf{Generation throughput (samples/s, log scale) vs. gFID.}
    Bubble area represents the minimum known training epochs.
    }
    \label{fig:generation_speed}
\end{wrapfigure}

\begin{table}[t]
\centering
\caption{
\textbf{Class-conditional ImageNet 256$\times$256 generation.}
Methods are grouped by grid-based, sequence-based, and
spatial-pyramid discrete tokenization.
Epochs report tokenizer+generator training for two-stage
systems and count joint end-to-end training once.
Guidance denotes CFG, ``Gen. steps'' denotes the number of steps used to generate an image, and ``--'' indicates unreported values.
}
  \label{tab:imagenet256_generation}
  \setlength{\tabcolsep}{2.7pt}
  \renewcommand{\arraystretch}{1.16}
  \resizebox{\textwidth}{!}{%
  \begin{tabular}{@{}l c r c r r c rr rr@{}}
    \toprule
    \textbf{Method}
      & \textbf{Epochs}
      & \multicolumn{3}{c}{\textbf{Tokenizer}}
      & \multicolumn{2}{c}{\textbf{Generator}}
      & \multicolumn{2}{c}{\textbf{w/o guidance}}
      & \multicolumn{2}{c}{\textbf{w/ guidance}} \\
    \cmidrule(lr){3-5}
    \cmidrule(lr){6-7}
    \cmidrule(lr){8-9}
    \cmidrule(lr){10-11}
      &
      & \textbf{\#Params}
      & \textbf{\#Tokens}
      & \textbf{rFID$\downarrow$}
      & \textbf{\#Params}
      & \textbf{Gen. steps}
      & \textbf{gFID$\downarrow$}
      & \textbf{IS$\uparrow$}
      & \textbf{gFID$\downarrow$}
      & \textbf{IS$\uparrow$} \\
    \midrule
    \rowcolor{cadmiumgreen!12}
    \multicolumn{11}{c}{\textbf{Grid-based 2D Discrete Tokenization}} \\
    \addlinespace[1pt]
    VQGAN
      & -- & 23M & 16$\times$16 & 4.98
      & 1.4B & 256
      & 15.78 & 74.3 & -- & -- \\
    RQTrans
      & -- & 66M & 8$\times$8$\times$4 & 3.20
      & 1.4B & 68
      & 8.71 & 119.0 & 3.89 & 337.5 \\
    MaskGIT
      & --+500 & 66M & 16$\times$16 & 2.28
      & 227M & 8
      & 6.18 & 182.1 & -- & -- \\
    MAGVIT-v2
      & 270+1080 & 133M & 16$\times$16 & 1.17
      & 307M & 64
      & 3.65 & 200.5 & 1.78 & 319.4 \\
    LlamaGen-3B
      & --+300 & 72M & 16$\times$16 & 0.94
      & 3B & 256
      & 9.38 & 112.9 & 2.18 & 263.3 \\
    RAR-XXL
      & --+400 & 66M & 16$\times$16 & 2.28
      & 1.5B & 256
      & 3.26 & 193.3 & 1.48 & 326.0 \\
    VAR-d30
      & --+350 & 109M & 680 & 0.90
      & 2B & 10
      & -- & -- & 1.92 & 323.1 \\
    AliTok-L
      & --+800 & -- & 16+16$\times$16 & 0.86
      & 318M & 272
      & 1.98 & 200.8 & 1.38 & 326.2 \\
    Prologue L--XL
      & 200+950 & 86+305M & 16+16$\times$16 & 0.99
      & 685M & 272
      & 2.26 & -- & 1.46 & 257.7 \\
    GEAR-XL
      & --+800 & 72M & 16$\times$16 & 1.62
      & 775M & 256
      & 6.28 & 136.7 & 2.45 & 254.3 \\
    Bitdance-H-1x
      & --+800 & 460M & 16$\times$16 & --
      & 1.0B & 256
      & -- & -- & 1.24 & 304.4 \\
    PAR-3B-16$\times$
      & --+300 & -- & 24$\times$24
      & -- & 3.1B & 51
      & -- & -- & 2.88 & 262.5 \\
    SAR-FMT-XL
      & --+200 & -- & 16$\times$16
      & -- & 893M & 256
      & -- & -- & 2.76 & 273.8 \\
    DPAR-XL
      & --+300 & -- & 16$\times$16
      & -- & 789M & 142
      & -- & -- & 2.67 & 281.7 \\
    \midrule

    \rowcolor{cadmiumgreen!12}
    \multicolumn{11}{c}{\textbf{Sequence-based 1D Discrete Tokenization}} \\
    \addlinespace[1pt]
    TiTok-S-128
      & 200+300 & 22+22M & 128 & 1.71
      & 287M & 64
      & 4.44 & 168.2 & 1.97 & 281.8 \\
    \addlinespace[1pt]
    FlexTok d18-28
      & -- & 286M+1.1B & 1--256 & 1.45
      & 1.33B & 1--256
      & -- & -- & 1.86 & -- \\
    ReTok-S-B
      & -- & 232M & 1--256 & 1.01
      & 775M & 256
      & -- & -- & 2.27 & 245.9 \\
    Semanticist
      & -- & -- & 256 & 0.72
      & 343M & 32
      & -- & -- & 2.57 & 254.0 \\
    GigaTok-XL-XXL
      & --+300 & 2.9B & 256 & 0.79
      & 1.4B & 256
      & -- & -- & 1.98 & 256.8 \\
    VFMTok-3B
      & --+200 & -- & 256 & 0.89
      & 3.1B & 256
      & 2.04 & 280.4 & 2.07 & 267.6 \\
    ResTok
      & -- & 662M & 128 & 1.28
      & 326M & 9
      & -- & -- & 2.34 & 257.8 \\
    Hita-L
      & --+300 & -- & 569 & 1.03
      & 343M & --
      & 4.56 & -- & 2.86 & 267.3 \\
    EOSTok-H
      & 400 & 388M & 256 & 0.71
      & 644M & 256
      & 1.48 & 239.5 & 1.38 & 265.7 \\
    SpectralAR-d24
      & -- & -- & 64 & 4.03
      & 1B & 64
      & -- & -- & 2.13 & 307.7 \\
    \rowcolor{cadmiumgreen!12}
    \multicolumn{11}{c}{\textbf{Spatial-pyramid 1D Discrete Tokenization}} \\
    \textbf{Ours B}
      & 150 & 88+88M & 240 & 1.58
      & 114M & 16+3
      & 2.78 & 178.2 & 1.59 & 254.4 \\
    \textbf{Ours L}
      & 150 & 88+308M & 240 & 1.34
      & 691M & 16+3
      & 1.96 & 232.9 & \textbf{1.21} & 283.1 \\
    \bottomrule
  \end{tabular}
  }
\end{table}

\subsection{Generation Results on ImageNet}
\label{sec:main_results}
Table~\ref{tab:imagenet256_generation} compares grid-based,
sequence-based, and spatial-pyramid 1D models on ImageNet 256$\times$256.
Both Ours-B and Ours-L use 240 tokens and require 19
sequential decoding steps.
This compares with 64 steps for SpectralAR-d24~\citep{huang2025spectralar} and 256 for
GigaTok~\citep{xiong2025gigatok}, VFMTok~\citep{zheng2025vision}, and EOSTok-H~\citep{chu2026end}.
Figure~\ref{fig:generation_speed} and Appendix~\ref{sec:sampling_speed_comparison} complement
this comparison by showing generation throughput and gFID across the reported models.
Ours-B achieves an rFID of 1.58 and an unguided gFID of 2.78
with a 114M generator.
With CFG~\citep{ho2022classifier}, its gFID improves to 1.59,
compared with 1.48 for RAR-XXL's 1.5B generator~\citep{yu2025randomized}.
Ours-L further reduces rFID to 1.34 and guided gFID to 1.21,
the lowest guided gFID among the listed models.
Together with the matched comparison in Table~\ref{tab:training_ablation}, these results support the effectiveness of jointly designing hierarchical token representations and their autoregressive factorization.

\begin{figure}[t]
    \centering
    \includegraphics[width=\linewidth]{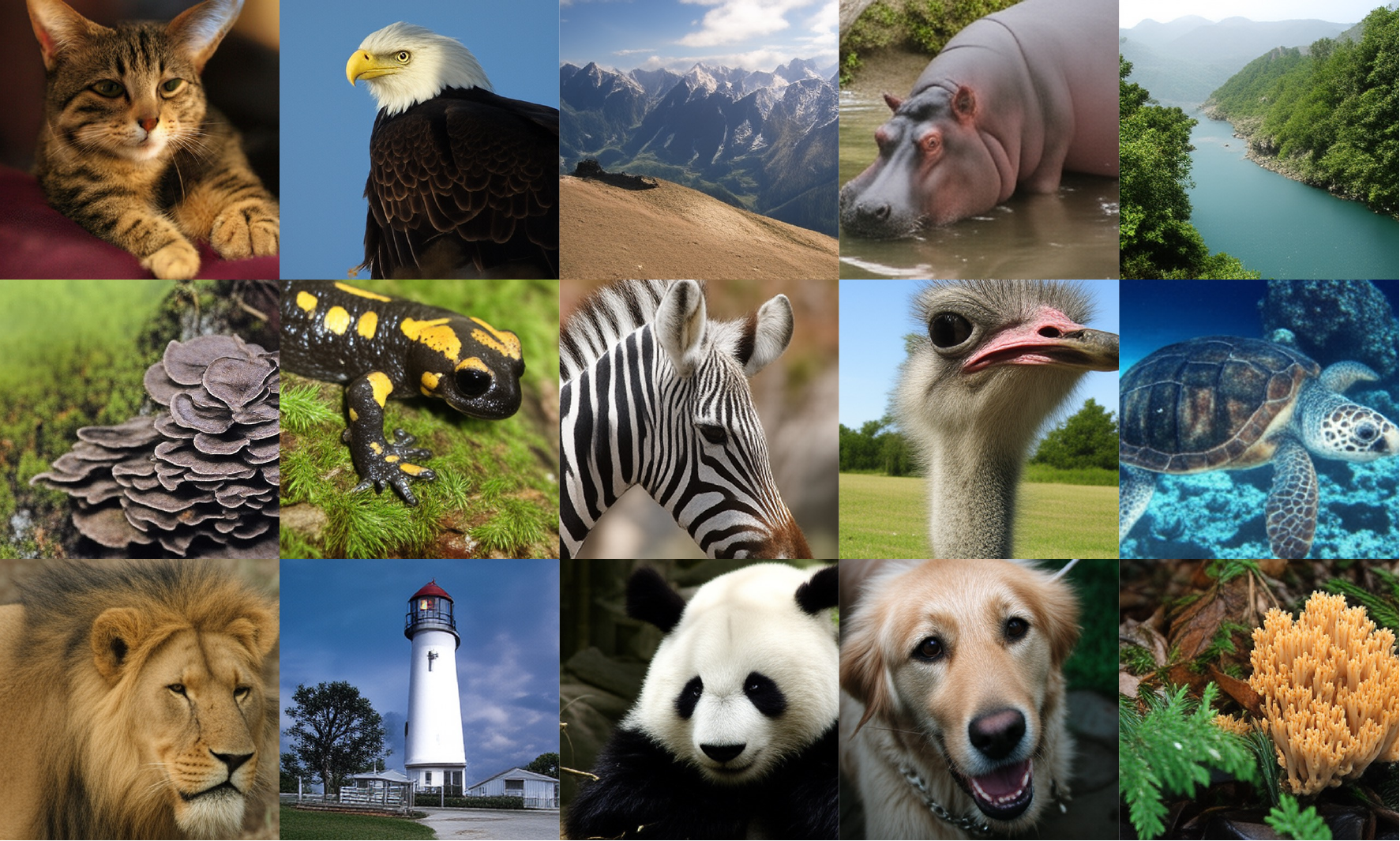}
    \caption{
    \textbf{Qualitative evaluation on ImageNet 512$\times$512.}
    }
    \label{fig:sample_512}
\vspace{-1em}
\end{figure}

To extend Ours-B to 512$\times$512, we add a $16\times16$ regional level, giving a per-cell token
allocation of $(16,8,4,2,1)$.
The model samples all 496 latent tokens in 20 steps, generating the 16 global tokens causally
and each of the four regional levels in parallel.
Table~\ref{tab:imagenet512_generation} reports an rFID of 2.46 for Ours-B and gFID scores of 3.10
without CFG and 1.71 with CFG.
Figure~\ref{fig:sample_512} shows samples at this resolution.

\begin{table}[t]
\centering
\small
\caption{\textbf{Class-conditional ImageNet 512$\times$512 generation.}
``Gen. steps'' denotes sequential sampling rounds, including denoising
iterations for diffusion models.
``Guidance'' refers to CFG.
}
\label{tab:imagenet512_generation}
\begingroup
\setlength{\tabcolsep}{4.0pt}
\renewcommand{\arraystretch}{1.12}
\scriptsize
\resizebox{\linewidth}{!}{%
\begin{tabular}{@{}l c c c c c c cc cc@{}}
    \toprule
    \textbf{Method} & \textbf{Epochs}
    & \multicolumn{3}{c}{\textbf{Tokenizer}}
    & \multicolumn{2}{c}{\textbf{Generator}}
    & \multicolumn{2}{c}{\textbf{w/o guidance}}
    & \multicolumn{2}{c}{\textbf{w/ guidance}} \\
    \cmidrule(lr){3-5}
    \cmidrule(lr){6-7}
    \cmidrule(lr){8-9}
    \cmidrule(lr){10-11}
    & & \textbf{\#Params} & \textbf{\#Tokens}
    & \textbf{rFID$\downarrow$}
    & \textbf{\#Params} & \textbf{Gen. steps}
    & \textbf{gFID$\downarrow$} & \textbf{IS$\uparrow$}
    & \textbf{gFID$\downarrow$} & \textbf{IS$\uparrow$} \\
    \midrule
    DiT-XL/2 & --+600 & -- & -- & 0.19 & 675M & 250
        & 12.03 & 105.3 & 3.04 & 240.8 \\
    MaskGIT & --+800 & -- & 32$\times$32 & 1.97 & 177M & 12
        & 7.32 & 156.0 & -- & -- \\
    MAGVIT-v2 & -- & -- & -- & 1.22 & 307M & 64
        & 3.07 & 213.1 & 1.91 & 324.3 \\
    TiTok-B-128 & -- & -- & 128 & 1.37 & 177M & 64
        & 4.17 & 181.0 & 2.13 & 261.2 \\
    VAR-d36-s & --+350 & 109M & 2240 & -- & 2.3B & 10
        & -- & -- & 2.63 & 303.2 \\
    \midrule
    \rowcolor{cadmiumgreen!12}
    \textbf{Ours-B} & 150 & 88+88M &  496 & 2.46
        & 98M & 16+4 & 3.10 & 165.9 &  1.71 &  258.2\\
    \bottomrule
\end{tabular}%
}
\endgroup
\end{table}

\subsection{Ablation Studies}
\label{sec:ablation}
Within the spatial-pyramid model, Table~\ref{tab:core_design_ablation}
compares one-shot parallel, eight-step MaskGIT-style masked~\citep{chang2022maskgit},
and causal global-token generation.
The Causal row corresponds to Ours in
Table~\ref{tab:training_ablation}, before auxiliary alignment.
gFID decreases from 30.32 with parallel prediction to 28.55
with masked prediction and 27.10 with causal generation.

Masked prediction yields the lowest rFID (2.58), while causal
generation gives the lowest gFID at the cost of 16 rather than eight
global steps.
Adding decoder-side DINOv2 alignment to causal generation
reduces rFID from 2.63 to 1.98 and gFID from 27.10 to 11.44.
These improvements come with higher LPIPS (0.24 to 0.26)
and lower PSNR (20.31 to 19.71) and SSIM (0.58 to 0.56).
Distribution-alignment post-training further lowers gFID
from 11.44 to 4.60 while leaving reconstruction metrics unchanged,
because it updates only the AR generator.

Further ablations examine
latent-token count and codebook size (Appendix~\ref{sec:additional_ablation}),
encoder attention masks (Appendix~\ref{sec:encoder_attention_ablation}),
regional prediction (Appendix~\ref{sec:regional_prediction_ablation}),
and model capacity (Appendix~\ref{sec:model_capacity_ablation}).
Appendix~\ref{sec:training_alignment_ablation} compares two-stage and end-to-end training and examines
how alignment affects both \textit{Vanilla} and \textit{Ours}.
\begin{table}[t]
\centering
\small
\caption{
\textbf{Global-token generation and auxiliary objectives.}
Parallel, Masked, and Causal use one, eight, and 16
global-token prediction steps, respectively.
The final row successively adds decoder-side DINOv2
alignment and distribution-alignment post-training to causal generation.
Post-training updates only the AR generator, leaving
reconstruction metrics unchanged.
}
\label{tab:core_design_ablation}
\begingroup
\setlength{\tabcolsep}{4.5pt}
\renewcommand{\arraystretch}{1.15}
\scriptsize
\resizebox{\linewidth}{!}{%
\begin{tabular}{@{}cccccccc@{}}
  \toprule
  \textbf{Setting}
    & \textbf{rFID}$\downarrow$
    & \textbf{LPIPS}$\downarrow$
    & \textbf{PSNR}$\uparrow$
    & \textbf{SSIM}$\uparrow$
    & \textbf{Global steps}
    & \textbf{gFID}$\downarrow$
    & \textbf{Thro.}$\uparrow$ \\
  \midrule
  Parallel
    & 2.86 & 0.25 & 20.26 & 0.57 & 1 & 30.32 & \textbf{146.61}\\
  Masked
    & 2.58 & 0.24 & 20.43 & 0.58 & 8 & 28.55 & 75.65\\
  Causal
    & 2.63 & 0.24 & 20.31 & 0.58 & 16 & 27.10 & 49.57 \\
  \rowcolor{cadmiumgreen!12}
  $+$ Auxiliary alignment
    & 1.98 & 0.26 & 19.71 & 0.56 & 16 & 11.44$\rightarrow$4.60 & 49.27\\
  \bottomrule
\end{tabular}
}
\endgroup
\end{table}

\section{Conclusion}
\label{sec:conclusion}
We introduced a \emph{\textbf{spatial-pyramid 1D visual representation}} that jointly
organizes global and regional tokens across multiple spatial granularities
within a single 1D sequence.
The matching AR model generates global tokens causally and
each regional level in parallel, conditioned on all coarser groups.
On ImageNet at $256\times256$ resolution, our method achieves a gFID of
1.21 with classifier-free guidance using only 19 sequential decoding
steps.
Ablation studies further demonstrate the effectiveness of the proposed
representation and factorization, while token-group interventions provide evidence for the complementary roles of global and regional tokens.

\section*{Reproducibility Statement}
We describe the model and experiments in
Sections~\ref{sec:method} and~\ref{sec:exp}.
Additional implementation details and evaluation protocols are provided in
Appendices~\ref{sec:more_detail} and~\ref{sec:evaluation_details}.
We plan to release our implementation and trained checkpoints upon publication.
\section*{AI Use Statement}
We used large language models to assist with manuscript drafting
and editing, the presentation of experimental results, and the
preparation of LaTeX figures and tables.
The authors reviewed the AI-assisted material and take responsibility for the
final content of the paper.
\section*{Acknowledgments}
We thank the anonymous reviewers for their constructive
feedback and insightful suggestions.
This work was supported by the National Natural Science
Foundation of China (Grant No.~U26D9049).

\bibliography{iclr2027_conference}
\bibliographystyle{iclr2027_conference}

\clearpage

\appendix
\section{Sampling Speed Comparison}
\label{sec:sampling_speed_comparison}
Figure~\ref{fig:generation_speed} visualizes the gFID--throughput
trade-off on ImageNet 256$\times$256.
Table~\ref{tab:sampling_speed_256} extends this comparison
with model size, sequential decoding steps, and peak allocated CUDA memory
for diffusion~\citep{peebles2023scalable,ma2024sit,yao2025vavae}
and autoregressive models.
We benchmark each model on one NVIDIA
RTX 4090 with batch size 16, using its reported sampling configuration.
After one warm-up batch, we record throughput and peak
allocated CUDA memory while generating 50,000 class-conditional samples
with balanced validation-set class labels.
With $N_1=16$, our $N_1+3$ schedule generates all 240
latent tokens in 19 sequential decoding steps.
Ours-B reaches 49.27 samples/s with 2.02 GB of peak
allocated CUDA memory, while Ours-L reaches 17.68 samples/s with 6.44 GB.
Both models exceed the listed flat token-wise AR baselines
in throughput, and Ours-B has the lowest peak allocated memory among
all compared systems.
\begin{table*}[h]
\centering
\small
\caption{\textbf{Sampling throughput and peak CUDA memory on ImageNet-256$\times$256.}
Throughput (samples/s) and peak memory (GB) are measured
on one NVIDIA RTX 4090 with batch size 16.
}
\label{tab:sampling_speed_256}
\setlength{\tabcolsep}{2pt}
\renewcommand{\arraystretch}{1.08}
\begin{tabular*}{\textwidth}{@{\extracolsep{\fill}}l *{5}{c}@{}}
\toprule
\textbf{Method} & \textbf{Params} & \textbf{gFID$\downarrow$}
& \textbf{Steps} & \textbf{Throughput$\uparrow$}
& \shortstack{\textbf{Memory (GB)}} \\
\midrule
\multicolumn{6}{l}{\textbf{Diffusion}} \\
REPA-XL/2       & 675M & 1.42 & 250  & 0.42  & 6.65 \\
SiT-XL/2        & 675M & 2.02 & 250  & 0.20  & 6.62 \\
LightningDiT-XL & 675M & 1.35 & 250  & 0.92  & 4.92 \\
\midrule
\multicolumn{6}{l}{\textbf{Autoregressive}} \\
AliTok-L         & 318M & 1.38 & 272  & 3.30  & 4.42 \\
GigaTok-XL-XXL   & 1.4B & 1.98 & 256  & 1.89  & 19.32 \\
MAR-H            & 943M & 1.55 & 256  & 0.12  & 5.61 \\
Prologue-L-XL    & 685M & 1.46 & 272  & 1.58  & 6.44 \\
VAR-d30          & 2B   & 1.92 & 10   & 18.10 & 15.46 \\
VFMTok-3B        & 3.1B & 2.07 & 256  & 2.65  & 11.96 \\
xAR-H            & 1.1B & 1.24 & 50   & 1.33  & 8.69 \\
RAR-XXL          & 1.5B & 1.48 & 256  & 2.74  & 10.04 \\
TiTok-S-128      & 287M & 1.97 & 64   & 4.68  & 4.46 \\
BitDance-B-16x   & 260M & 1.91 & 16   & 5.09  & 6.62 \\
BitDance-H-1x    & 1.0B & 1.24 & 256  & 0.45  & 9.31 \\
PAR-3B-16$\times$ & 3.1B & 2.88 & 51   & 2.55  & 15.81 \\
FAR-H            & 812M & 3.21 & 10   & 1.99  & 5.01 \\
\midrule
\rowcolor{cadmiumgreen!12}
\textbf{Ours-B}  & 114M & 1.59 & 16+3 & 49.27 & 2.02 \\
\rowcolor{cadmiumgreen!12}
\textbf{Ours-L}  & 691M & 1.21 & 16+3 & 17.68 & 6.44 \\
\bottomrule
\end{tabular*}
\vspace{-0.15in}
\end{table*}

\section{Ablation Studies on Latent and Codebook Capacity}
\label{sec:additional_ablation}
Table~\ref{tab:latent_count_ablation} examines how hierarchical
token allocation and codebook size affect reconstruction, generation,
and decoding steps.
With 32 global tokens, expanding from two levels
(64 tokens) to four (256 tokens) lowers rFID from 3.53 to 1.91
but raises gFID from 8.52 to 10.67.
At 128 tokens, allocations $(16,4,2,1)$ and $(32,8,4,0)$
give similar reconstruction quality.
The four-level allocation achieves lower gFID
(8.88 vs.\ 9.91) with 19 rather than 34 sequential decoding steps.
Although increasing the budget from 240 to 256 tokens
improves all five quality metrics, we retain 240 tokens for 19
rather than 35 sequential steps.
At 176 tokens, $K=16{,}384$ yields the best reported
metrics, with gFID varying non-monotonically across codebook sizes.
\begin{table}[t]
\centering
\small
\caption{
\textbf{Effects of hierarchical token allocation and codebook size.}
$N_s$ gives the tokens per cell at level $s$,
with zero indicating an omitted level.
Allocations vary at $K=16{,}384$, and codebook sizes
vary at allocation $(16,8,4,1)$, with other settings fixed.
``Gen. steps'' counts $N_1$ global steps plus one
parallel step per active regional level.
}
\label{tab:latent_count_ablation}
\label{tab:codebook_size_ablation}
\setlength{\tabcolsep}{3.0pt}
\renewcommand{\arraystretch}{1.15}
\begin{tabular*}{\linewidth}{@{\extracolsep{\fill}}l *{8}{c}@{}}
\toprule
\textbf{$(N_1,N_2,N_3,N_4)$}
  & \textbf{$|\bm z|$}
  & \textbf{Gen. steps}
  & \textbf{K}
  & \textbf{rFID}$\downarrow$
  & \textbf{LPIPS}$\downarrow$
  & \textbf{PSNR}$\uparrow$
  & \textbf{SSIM}$\uparrow$
  & \textbf{gFID}$\downarrow$ \\
\midrule
$(4,2,1,1)$ & 92 & 4+3 & \multirow{3}{*}{16{,}384}
  & 2.97 & 0.32 & 18.16 & 0.47 & 9.30 \\
$(8,4,2,1)$ & 120 & 8+3 &
  & 2.84 & 0.30 & 18.63 & 0.49 & 9.74 \\
$(16,4,2,1)$ & 128 & 16+3 &
  & 2.56 & 0.30 & 18.71 & 0.50 & 8.88 \\
\midrule
\multirow{4}{*}{$(16,8,4,1)$} & \multirow{4}{*}{176} & \multirow{4}{*}{16+3} & 1{,}024
  & 2.85 & 0.31 & 18.59 & 0.50 & 10.86 \\
  & & & 2{,}048 & 2.54 & 0.30 & 18.80 & 0.51 & 10.42 \\
  & & & 4{,}096 & 2.42 & 0.29 & 18.81 & 0.51 & 10.96 \\
  & & & 16{,}384 & 2.26 & 0.28 & 19.16 & 0.53 & 10.08 \\
\midrule
\rowcolor{cadmiumgreen!12}
$(16,8,4,2)$ & 240 & 16+3 & \multirow{4}{*}{16{,}384}
  & 1.98 & 0.26 & 19.71
  & 0.56 & 11.44 \\
$(32,8,4,2)$ & 256 & 32+3 &
  & 1.91 & 0.25 & 20.00
  & 0.57 & 10.67 \\
$(32,8,4,0)$ & 128 & 32+2 &
  & 2.57 & 0.30 & 18.73
  & 0.50 & 9.91 \\
$(32,8,0,0)$ & 64 & 32+1 &
  & 3.53 & 0.34 & 17.55
  & 0.44 & 8.52 \\
\bottomrule
\end{tabular*}
\vspace{-0.05in}
\end{table}
\begin{table}[t]
  \centering
  \small
  \caption{
  \textbf{Effect of encoder latent-to-latent attention under
  fixed spatial patch access.}
  }
  \label{tab:encoder_attention_ablation}
  \setlength{\tabcolsep}{2.5pt}
  \renewcommand{\arraystretch}{1.15}
  \begin{tabular*}{0.8\linewidth}{@{\extracolsep{\fill}}l *{5}{c}@{}}
    \toprule
    \textbf{Pattern}
      & \textbf{rFID}$\downarrow$
      & \textbf{LPIPS}$\downarrow$
      & \textbf{PSNR}$\uparrow$
      & \textbf{SSIM}$\uparrow$
      & \textbf{gFID}$\downarrow$ \\
    \midrule
    Full
      & 2.57 & 0.24 & 20.37 & 0.58 & 28.61 \\
    \rowcolor{cadmiumgreen!12}
    Stage-causal
      & 2.63 & 0.24 & 20.31 & 0.58 & 27.10 \\
    \bottomrule
  \end{tabular*}
  \vspace{-0.15in}
\end{table}

\section{Ablation Studies on Encoder Attention Mask}
\label{sec:encoder_attention_ablation}
Table~\ref{tab:encoder_attention_ablation} compares full and stage-causal encoder latent-to-latent
attention masks while keeping spatial patch access fixed.
Replacing the stage-causal mask (Figure~\ref{fig:attn_mask}(a)) with full 
latent-to-latent attention lowers rFID from 2.63 to 2.57 and raises PSNR from 20.31 to 20.37.
We retain the stage-causal mask for its lower gFID
(27.10 vs. 28.61) and consistency with the AR model's global-to-local
prediction order.

\section{Ablation Studies on Regional Token Prediction}
\label{sec:regional_prediction_ablation}
Table~\ref{tab:regional_prediction_ablation} compares parallel,
token-wise causal, and masked regional prediction under the same
spatial-pyramid design and matched joint training
(100K steps, batch size 128).
Global prediction remains causal, and each masked regional level
uses eight rounds.
Fully parallel regional prediction has higher gFID than fully
causal prediction (27.10 vs.\ 25.83), but delivers
11.3$\times$ the throughput in 19 rather than 240 steps.
Masking L1 and L2 achieves the lowest tested gFID (22.50)
in 33 steps; parallel prediction provides 1.7$\times$ its throughput.
Extending either causal or masked prediction to L3 increases
the step count and worsens gFID.
We therefore retain parallel regional prediction to balance
quality and efficiency.
\begin{table}[h]
\centering
\caption{
\textbf{Regional prediction strategies under the same training settings.}
L1--L3 denote regional levels from coarse to fine.
P, C, and M denote parallel, causal, and masked prediction.
Steps counts all sequential sampling rounds, including 16 causal
global-token predictions.
Thro. denotes sampling and decoding throughput in samples/s.
}
\label{tab:regional_prediction_ablation}
\setlength{\tabcolsep}{2.5mm}
\renewcommand{\arraystretch}{1.0}
\arrayrulecolor{black}
\fontsize{8}{9.5}\selectfont
\resizebox{0.97\textwidth}{!}{%
\begin{tabular}{lll*{7}{c}}
  \toprule
  \textbf{L1} & \textbf{L2} & \textbf{L3}
    & \textbf{rFID}$\downarrow$
    & \textbf{LPIPS}$\downarrow$
    & \textbf{PSNR}$\uparrow$
    & \textbf{SSIM}$\uparrow$
    & \textbf{Steps}$\downarrow$
    & \textbf{Thro.}$\uparrow$
    & \textbf{gFID}$\downarrow$ \\
  \midrule
  \rowcolor{cadmiumgreen!8}
  P & P & P
    & 2.63 & 0.24 & 20.31 & 0.58 & \textbf{19} & \textbf{49.57} & 27.10 \\
  C & P & P
    & 2.49 & 0.24 & 20.29 & 0.58 & 50 & 19.53 & 27.36 \\
  C & C & P
    & 2.51 & 0.24 & 20.25 & 0.58 & 113 & 9.10 & 24.23 \\
  C & C & C
    & 2.65 & 0.24 & 20.20 & 0.58 & 240 & 4.39 & 25.83 \\
  M & P & P
    & 2.64 & 0.25 & 20.18 & 0.57 & 26 & 36.06 & 23.02 \\
  M & M & P
    & 2.69 & 0.25 & 20.19 & 0.58 & 33 & 28.62 & \textbf{22.50} \\
  M & M & M
    & 2.50 & 0.24 & 20.28 & 0.58 & 40 & 20.37 & 26.39 \\
  \bottomrule
\end{tabular}
}
\vspace{-0.15in}
\end{table}
\begin{table}[t]
\centering
\small
\caption{
\textbf{Model configurations for capacity ablations.}
Tokenizer entries follow encoder/decoder order;
parameter counts are in millions (M).
}
\label{tab:capacity_configs}
\setlength{\tabcolsep}{2.5mm}
\renewcommand{\arraystretch}{1.0}
\arrayrulecolor{black}
\resizebox{0.9\textwidth}{!}{
\begin{tabular*}{\textwidth}{@{\extracolsep{\fill}}lcccc}
  \toprule
  \textbf{Size} & \textbf{Params (M)} & \textbf{Layers}
    & \textbf{Dim} & \textbf{Heads} \\
  \midrule
  \multicolumn{5}{l}{\textit{Tokenizer (Encoder/Decoder)}} \\
  S--S & 34/33 & 10/10 & 512/512 & 8/8 \\
  S--B & 34/88 & 10/12 & 512/768 & 8/12 \\
  B--B & 88/88 & 12/12 & 768/768 & 12/12 \\
  L--B & 308/88 & 24/12 & 1024/768 & 16/12 \\
  B--L & 88/308 & 12/24 & 768/1024 & 12/16 \\
  \midrule
  \multicolumn{5}{l}{\textit{AR Model}} \\
  B & 114 & 12 & 768 & 12 \\
  L & 346 & 24 & 1024 & 16 \\
  XL & 691 & 32 & 1280 & 20 \\
  \bottomrule
\end{tabular*}
}
\end{table}
\begin{table}[t]
\centering
\small
\caption{
\textbf{Model capacity ablations under the same training settings.}
Configurations follow encoder--decoder--AR order.
Thro. denotes sampling and decoding throughput in samples/s.
}
\label{tab:capacity_results}
\setlength{\tabcolsep}{2.5mm}
\renewcommand{\arraystretch}{1.0}
\arrayrulecolor{black}
\fontsize{8}{9.5}\selectfont
\resizebox{\textwidth}{!}{%
\begin{tabular}{*{8}{c}}
  \toprule
    \textbf{(E--D--AR)}
    & \textbf{rFID}$\downarrow$
    & \textbf{LPIPS}$\downarrow$
    & \textbf{PSNR}$\uparrow$
    & \textbf{SSIM}$\uparrow$
    & \textbf{gFID}$\downarrow$
    & \textbf{Thro.}$\uparrow$
    & \textbf{Memory (GB)}$\downarrow$ \\
  \midrule
  S--S--B & 2.33 & 0.27 & 19.55 & 0.55 & 12.31 & 52.26 & 1.82 \\
  S--B--B & 1.97 & 0.26 & 19.73 & 0.56 & 12.63 & 49.27 & 2.02 \\
  \rowcolor{cadmiumgreen!8}
  B--B--B & 1.98 & 0.26 & 19.71 & 0.56 & 11.44 & 49.27 & 2.02 \\
  L--B--B & 1.86 & 0.26 & 19.67 & 0.55 & 8.58 & 49.27 & 2.02 \\
  B--L--B & 1.89 & 0.24 & 19.95 & 0.56 & 11.53 & 42.55 & 2.85 \\
  B--B--L & 1.84 & 0.26 & 19.76 & 0.55 & 9.30 & 28.04 & 3.52 \\
  B--L--XL & 1.81 & 0.24 & 20.00 & 0.57 & 7.01 & 17.68 & 6.44 \\
  \bottomrule
\end{tabular}%
}
\end{table}
\section{Ablation Studies on Model Capacity}
\label{sec:model_capacity_ablation}
Table~\ref{tab:capacity_configs} summarizes the model configurations.
We vary encoder, decoder, and AR capacity while keeping
100K joint-training steps, decoder-side DINOv2 alignment,
and 240 tokens fixed.
Table~\ref{tab:capacity_results} shows that, with decoder and AR
capacity fixed at B, scaling the encoder from S to B to L lowers
gFID from 12.63 to 11.44 to 8.58 at unchanged throughput.
Scaling the AR generator from B to L also improves gFID (9.30),
but reduces throughput from 49.27 to 28.04 samples/s.
Increasing decoder capacity alone improves rFID but not gFID
in both tested comparisons.
The B--L--XL configuration achieves the lowest tested rFID (1.81)
and gFID (7.01), at 17.68 samples/s.

\section{Ablation Studies on Training Strategy and Auxiliary Alignment}
\label{sec:training_alignment_ablation}
Table~\ref{tab:two_stage} compares two-stage and end-to-end training for \textit{Vanilla} and \textit{Ours} at a batch size of 128. %
We train the tokenizer and AR generator jointly for 100K steps or train each for 100K steps in sequence, freezing the tokenizer during AR training. %
Two-stage training improves all four reconstruction metrics for both models, while joint training lowers gFID from 40.39 to 38.06 for \textit{Vanilla} and from 29.19 to 27.10 for \textit{Ours}. %
Before alignment, \textit{Ours} achieves lower rFID and gFID than \textit{Vanilla} under both training strategies. %
Adding decoder-side DINOv2 alignment during joint training lowers gFID to 15.20 for \textit{Vanilla} and 11.44 for \textit{Ours}. %
With the tokenizers frozen, distribution-alignment post-training further lowers gFID to 8.21 and 4.60, respectively.
\begin{table}[h]
\centering
\small
\caption{
  \textbf{Training strategy and auxiliary alignment for the Vanilla and Ours models.}
  Two-stage step counts give tokenizer and AR updates in that order.
  In rows with decoder-side DINOv2 alignment, arrows show gFID before and after
  distribution-alignment post-training.
}
\label{tab:two_stage}
\setlength{\tabcolsep}{2.5mm}
\renewcommand{\arraystretch}{1.0}
\resizebox{\textwidth}{!}{%
\begin{tabular}{@{}lc*{6}{c}}
    \toprule
    \textbf{Training}
      & \textbf{Method}
      & \textbf{rFID}$\downarrow$
      & \textbf{LPIPS}$\downarrow$
      & \textbf{PSNR}$\uparrow$
      & \textbf{SSIM}$\uparrow$
      & \textbf{gFID}$\downarrow$
      & \textbf{Thro.}$\uparrow$ \\
    \midrule
      & Vanilla
      & 4.04 & 0.29 & 18.99
      & 0.39 & 40.39 & 4.43\\
    \cellcolor{white}\multirow{-2}{*}{\shortstack[l]{Two-stage\\100K$+$100K}}
      & \textbf{Ours}
      & 2.51 & 0.21 & 20.94
      & 0.59 & 29.19 & 49.57\\
    \addlinespace[5pt]
      & Vanilla
      & 4.82 & 0.35 & 18.14 & 0.37 & 38.06 & 4.43\\
      &$+$ Auxiliary alignment
      & 4.03 & 0.36 & 17.76 & 0.35 & 15.20$\rightarrow$8.21 & 4.14\\
      & \textbf{Ours}
      & 2.63 & 0.24 & 20.31 & 0.58 & 27.10 & 49.57\\
      \rowcolor{cadmiumgreen!8}
    \cellcolor{white}\multirow{-4}{*}{\shortstack[l]{End-to-end\\100K joint}}
      &$+$ Auxiliary alignment
      & \textbf{1.98} & 0.26 & 19.71 & 0.56 & 11.44$\rightarrow$\textbf{4.60} & 49.27 \\
    \bottomrule
\end{tabular}%
}
\end{table}
\begin{figure}[t]
    \centering
    \includegraphics[width=\linewidth]{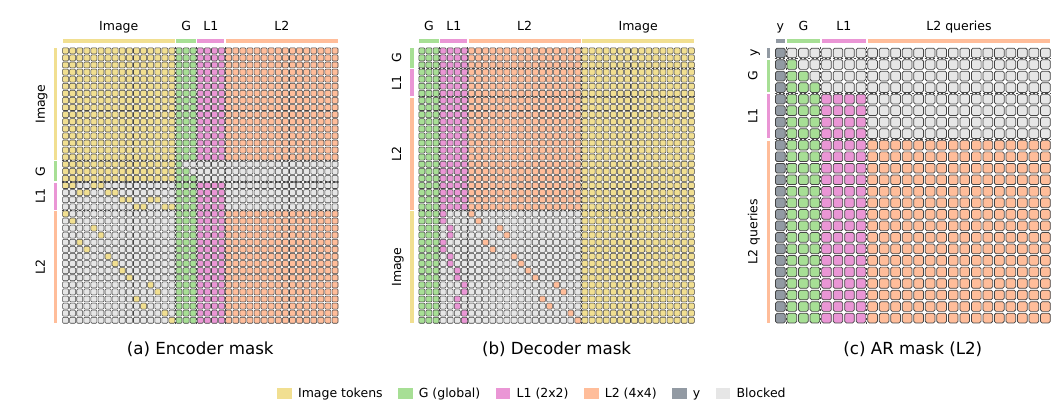}
    \caption{
    \textbf{Encoder (a), decoder (b), and $L_2$-stage AR (c)
    attention masks.}
    The schematic uses 4$\times$4 patches and $[3,4,16]$
    tokens at grid sizes $[1,2,4]$.
    Colored and gray cells indicate allowed and blocked
    attention, respectively.
    In (c), $y$ is the class-conditioned start embedding,
    \texttt{G}/\texttt{L1} are prefix tokens, and
    \texttt{L2 queries} are parallel prediction queries.
    }
    \label{fig:attn_mask}
\end{figure}

\section{Attention Mask Design}
\label{sec:attention_masks}

Encoder patch tokens attend to all patches and latent
tokens (Figure~~\ref{fig:attn_mask}(a)).
Latents directly access patches only within their
assigned cells, which cover the full image for global tokens.
Latent-to-latent attention is causal for global tokens
and restricted to the same or coarser levels for regional tokens.
In the decoder (Figure~~\ref{fig:attn_mask}(b)), patch queries
interact bidirectionally and directly access only latents whose cells
contain their positions.
Decoder latent tokens retain full access to all
latent tokens and patch queries.
AR training evaluates each stage separately, using
shifted inputs for global tokens and parallel prediction queries
for regional tokens.
Regional queries attend to the class-conditioned prefix
of all coarser token embeddings and to one another, while prefix
positions cannot attend to these queries.
Current-level target embeddings are excluded, and only
query outputs contribute to that level's predictions.
Prefixes use encoded ground-truth tokens during
training and previously sampled tokens during inference.
Figure~~\ref{fig:attn_mask}(c) illustrates a regional stage,
where \texttt{G} and \texttt{L1} denote prefix tokens and
\texttt{L2 queries} denotes prediction positions.
Thus, the global block depicts prefix context rather
than shifted global-training inputs.
Algorithm~\ref{alg:stagewise_ar_training} specifies the
four stage evaluations, mask construction, and token-averaged AR loss.
\begingroup
\setlength{\algomargin}{1.5em}
\begin{algorithm}[t]
\small
\SetAlgoNlRelativeSize{-1}
\SetNlSkip{0.5em}
\caption{Stage-wise Teacher Forcing for Global-to-Local AR Training at 256$\times$256}
\label{alg:stagewise_ar_training}
\SetKwInOut{KwInput}{Inputs}
\SetKwInOut{KwSetting}{Settings}
\newcommand{\StageARCommentStyle}[1]{\textcolor{black!55}{\footnotesize\itshape #1}}
\SetCommentSty{StageARCommentStyle}
\KwInput{
    Detached targets $\{\bm z^{(s)}\}_{s=1}^{S}$,
    differentiable STE embeddings $\{\bm e^{(s)}\}_{s=1}^{S}$
    (Eq.~\ref{eq:ste_quantized_embeddings}), and class-conditioned start
    embedding $y$ for the same batch of $B$ images.
}
\KwSetting{$S=4$ levels, with $C_s=4^{s-1}$ cells and $N_s$ tokens per
    cell, giving $T_s=C_sN_s$ tokens per level.
    All stages share the AR model $F_\theta$, and the regional stages share a learned query vector  $\bm q$. %
    The coarser prefix is
    $\bm e^{(<s)}=[\bm e^{(1)};\ldots;\bm e^{(s-1)}]$.
}
$\ell \gets 0$\;
\For{$s \gets 1$ \KwTo $S$}{
    \eIf{$s=1$}{
        $\bm u \gets [y,\bm e_1^{(1)},\ldots,\bm e_{T_1-1}^{(1)}]$\;
        $\bm M \gets \operatorname{CausalMask}(T_1)$\tcp*[r]{Current and earlier positions.}
    }{
        $\bm q_{\mathrm{AR}}^{(s)} \gets \operatorname{Repeat}(\bm q,T_s)$\;
        $\bm u \gets [y,\bm e^{(<s)},\bm q_{\mathrm{AR}}^{(s)}]$\tcp*[r]{No current-level target embeddings.}
        \tcp{Prefix: $y$ sees itself; global tokens see $y$ and causal global context.}
        \tcp{Regional prefix tokens see $y$, their level, and all coarser levels.}
        \tcp{Queries see the prefix and one another; the prefix cannot see queries.}
        $\bm M \gets \operatorname{StageMask}(T_1,\ldots,T_s)$\;
    }
    $\bm a \gets F_\theta(\bm u;\bm M)$\tcp*[r]{Code logits with positional encoding.}
    $\bm a^{(s)} \gets \operatorname{Tail}_{T_s}(\bm a)$\tcp*[r]{Select the last $T_s$ prediction positions.}
    \tcp{Accumulate per-token cross-entropy over this batch and level.}
    $\ell \gets \ell + \sum_{b=1}^{B}\sum_{i=1}^{T_s}
        \operatorname{CE}(\bm a_{b,i}^{(s)},z_{b,i}^{(s)})$\;
}
\Return{$\mathcal L_{\mathrm{AR}}^{\mathrm{hier}}
    = \ell / \bigl(B\sum_{s=1}^{S}T_s\bigr)$}\;
\end{algorithm}
\endgroup

\section{Details of Training Loss}
\label{sec:alignment_details}

\subsection{Decoder-Side Representation Alignment}
\label{subsec:decoder_alignment}
Following prior methods~\citep{xiong2025gigatok,chu2026end,yao2025vavae,you2026advanced}, we supplement
reconstruction with decoder-side supervision from a frozen
DINOv2 ViT-L/14 encoder~\citep{oquab2023dinov2}.
Let $h_s(x)$ denote the decoder hidden
state at patch position $s$ for image $x$, computed from quantized
encoder features.
DINOv2 receives the same image after ImageNet
normalization and resizing to 224$\times$224, producing a
16$\times$16 grid of 1,024-dimensional final patch features.
A learned linear projection maps $h_s(x)$ to the teacher's feature dimension. %
With 256$\times$256 images and decoder patches of
size 16, the spatial grids match directly.
Otherwise, the projected decoder feature map is
resized by bilinear interpolation to match the teacher grid.

We minimize the mean cosine distance between projected decoder features $u_{b,p}$ 
and teacher features $v_{b,p}$ at corresponding positions on the teacher grid. %
\begin{equation}\label{eq:decoder_alignment_loss}
\mathcal L_{\mathrm{align}}=\frac{1}{BP}\sum_{b=1}^{B}\sum_{p=1}^{P}
\left(1-\frac{u_{b,p}^{\top}v_{b,p}}{\lVert u_{b,p}\rVert_2\lVert v_{b,p}\rVert_2}\right),
\end{equation}
where $B$ is the batch size and $P$ is the number of spatial positions.
Teacher features are detached, while gradients
update the projection and decoder and reach the encoder through
the quantizer's straight-through estimator.
During joint training, the weight in
Eq.~(\ref{eq:complete_training_objective}) follows
$\lambda_{\mathrm{align}}(t)=\min(t/20{,}000,1)$, where $t$ is
the training step.
Neither the teacher nor the projection is needed
for reconstruction or generation at inference.

\subsection{Distribution-Alignment Post-Training}
\label{app:distribution_alignment}
After joint training, Fr\'echet distribution-alignment
post-training~\citep{yang2026representation,zhang2026beyond} updates
only the AR model to match decoded and real-image distributions.
The tokenizer and representation network remain
frozen throughout this stage.
At each iteration, uniformly sampled class labels
condition hierarchical token sampling.
The detached sequence is replayed through the AR
model to recompute logits with the corresponding classifier-free
guidance.

Let $s_i$ denote the sampled token at position $i$,
$e_k$ a frozen $\ell_2$-normalized codebook embedding, and $\ell_{i,k}$ the
replay logit for code $k$.
We pass image-level gradients through discrete
tokens using the straight-through assignment
\begin{equation}\label{eq:post_training_ste}
p_{i,k}=\operatorname{softmax}_{k}(\ell_i/\tau),\qquad \bar e_i=\sum_{k=1}^{K}p_{i,k}e_k,\qquad \widetilde e_i=\bar e_i+\operatorname{sg}(e_{s_i}-\bar e_i).
\end{equation}
Here, $\operatorname{sg}$ denotes stop-gradient,
preserving the sampled hard embedding in the forward pass.
Backward gradients use full-codebook soft
assignments with $\tau=1$, ignoring any top-$k$ or top-$p$
truncation used during hard sampling.
Sampled contexts remain fixed, so gradients do
not traverse the full sampling trajectory.

The frozen decoder maps $\widetilde e$ to images,
which undergo differentiable preprocessing before a frozen
Inception-v3~\citep{szegedy2016rethinking} extracts 2,048-dimensional
pooled features.
We initialize running first and second moments
from 50,000 class-balanced generated images and update them
across batches using exponential moving averages:
\begin{equation}\label{eq:post_training_moments}
\begin{aligned}
\mu_t&=\beta\,\operatorname{sg}(\mu_{t-1})+(1-\beta)\frac{1}{B}\sum_{b=1}^{B}f_b,\\
M_t&=\beta\,\operatorname{sg}(M_{t-1})+(1-\beta)\frac{1}{B}\sum_{b=1}^{B}f_bf_b^\top, \Sigma_t=M_t-\mu_t\mu_t^\top .
\end{aligned}
\end{equation}
Here, $f_b$ is a generated-image feature and $B$ the
global batch size.
Gradients pass only through current-batch
features, with historical moments detached.
We use fixed real-image statistics
$(\mu_r,\Sigma_r)$ from JiT~\citep{li2026back}.
The Fr\'echet distance and normalized optimization
objective are then given by
\begin{equation}\label{eq:distribution_post_training_loss}
\begin{aligned}
d_t&=\lVert\mu_t-\mu_r\rVert_2^2+\operatorname{tr}\!\left[\Sigma_t+\Sigma_r-2\left(\Sigma_r^{1/2}\Sigma_t\Sigma_r^{1/2}\right)^{1/2}\right],
\mathcal L_{\mathrm{dist}}&=\frac{d_t}{\operatorname{sg}(d_t)+\epsilon}, \epsilon=0.01.
\end{aligned}
\end{equation}
The detached denominator rescales Fr\'echet
gradients, which reach the replay logits through the frozen
feature extractor and decoder.
Table~\ref{tab:implementation_training} summarizes the post-training
hyperparameters and inference configuration for each model.

\section{Representation Analysis}
\label{sec:representation_analysis}

We characterize the representations in
Figure~\ref{fig:ours_vs_vanilla_triptych}(a,b) through ImageNet
linear separability and alignment with DINOv2-g
(ViT-g/14)~\citep{oquab2023dinov2}.
Here, \textit{Vanilla} denotes the flat 1D baseline in
Section~\ref{sec:preliminaries}, whereas \textit{Ours} uses the
spatial-pyramid representation.
At 100K training steps, both models are evaluated using 16, 48, 112, and 240 latent tokens. %
These inputs comprise cumulative groups for \textit{Ours} and equal-length prefixes for \textit{Vanilla}. %

\textbf{Feature extraction.}
For each frozen model and token budget, we spatially
average image patch-query hidden states from the third decoder
block, before alignment projection.
Images are deterministically resized and center-cropped
to 256$\times$256, and features are extracted under null-class
conditioning to exclude ground-truth labels.
This diagnostic setting introduces a conditioning
shift relative to class-conditioned training.
For the external reference, we use frozen
DINOv2-g features obtained by averaging its final normalized
patch tokens, excluding the class token.
DINOv2-g receives the same image crops, further
resized to 224$\times$224 using bicubic interpolation.

\textbf{Linear probing.}
Following REPA~\citep{yu2024repa}, we train a linear
classifier for each model and token budget, preceded by batch
normalization without learnable affine parameters.
Classifiers are trained on the ImageNet training
split using cross-entropy loss and Adam for 90 epochs with a
batch size of 16,384.
The learning rate follows cosine decay from
$10^{-3}$, with no warmup or weight decay.
Figure~\ref{fig:ours_vs_vanilla_triptych}(a) reports
final-epoch validation top-1 accuracy, with higher values
indicating greater linear separability.
The dashed DINOv2-g reference is evaluated using
the same probing protocol.
\begin{table*}[t]
\centering
\small
\caption{\textbf{Model architectures, training hyperparameters, and sampling settings on ImageNet.}}
\label{tab:implementation_training}
\begingroup
\fontsize{8}{9.5}\selectfont
\setlength{\tabcolsep}{3pt}
\renewcommand{\arraystretch}{1.12}
\begin{tabular*}{\textwidth}{@{\extracolsep{\fill}}l*{3}{c}@{}}
\toprule
\textbf{Setting}
  & \shortstack[c]{\textbf{Ours-B}\\256$\times$256}
  & \shortstack[c]{\textbf{Ours-L}\\256$\times$256}
  & \shortstack[c]{\textbf{Ours-B}\\512$\times$512} \\
\midrule
\multicolumn{4}{l}{\textbf{Tokenizer Configs}} \\
Patch size & 16 & 16 & 16 \\
Encoder depth / width / heads & 12 / 768 / 12 & 12 / 768 / 12 & 12 / 768 / 12 \\
Decoder depth / width / heads & 12 / 768 / 12 & 24 / 1024 / 16 & 12 / 768 / 12 \\
Encoder parameters & 88.13M & 88.13M & 87.54M \\
Decoder parameters & 87.90M & 307.67M & 88.49M \\
Tokenizer GFLOPs & 93.71 + 93.71 & 93.71 + 324.37 & 344.80 + 344.80 \\
Latent tokens & 240 & 240 & 496 \\
Total tokens per level & 16 / 32 / 64 / 128 & 16 / 32 / 64 / 128 & \shortstack{16 / 32 / 64 / 128 / 256} \\
Reconstruction L2 / LPIPS weights & 1 / 1 & 1 / 1 & 1 / 1 \\
GAN generator loss weight & 0.1 & 0.1 & 0.1 \\
Aligned decoder block / Alignment weight  & 3 / 1 & 5 / 1 & 3 / 1\\
\midrule
\multicolumn{4}{l}{\textbf{Quantizer Configs}} \\
Codebook size / Code dimension & 16,384 / 64 & 16,384 / 64 & 4,096 / 64 \\
Commitment coefficient & 0.25 & 0.25 & 0.25 \\
Loss weight & 1 & 1 & 1 \\
\midrule
\multicolumn{4}{l}{\textbf{AR Model Configs}} \\
Depth / width / heads & 12 / 768 / 12 & 32 / 1280 / 20 & 12 / 768 / 12 \\
AR parameters & 113.90M & 690.88M & 98.17M \\
AR GFLOPs (one full-sequence forward pass) & 49.81 & 327.91 & 101.38 \\
AR cross-entropy weight & 0.1 & 0.1 & 0.1 \\
\midrule
\multicolumn{4}{l}{\textbf{Training Details}} \\
Global training batch & 256 & 256 & 256 \\
Epochs & 150 & 150 & 150 \\
Optimizer & AdamW & AdamW & AdamW \\
Peak / Final AdamW learning rate & $10^{-4}$ / $10^{-5}$ & $10^{-4}$ / $10^{-5}$ & $10^{-4}$ / $10^{-5}$\\
AdamW $(\beta_1,\beta_2)$, Tokenizer & (0,0.99) & (0,0.99) & (0,0.99) \\
AdamW $(\beta_1,\beta_2)$, AR & (0.9,0.99) & (0.9,0.99) & (0.9,0.99)\\
\midrule
\multicolumn{4}{l}{\textbf{Distribution-alignment Post-training}} \\
Global post-training batch & 256 & 128 & 128 \\
Optimizer & AdamW & AdamW & AdamW \\
Peak learning rate / Cosine floor & $10^{-6}$ / $10^{-7}$ & $5\times10^{-7}$ / $5\times10^{-8}$ & $5\times10^{-7}$ / $5\times10^{-8}$ \\
AdamW $(\beta_1,\beta_2)$ & (0.9,0.95) & (0.9,0.95) & (0.9,0.95) \\
Learning-rate schedule & Warmup + cosine &  Warmup + cosine & Warmup + cosine \\
Feature-statistics EMA decay & 0.999 & 0.9995 & 0.9995 \\
\midrule
\multicolumn{4}{l}{\textbf{Autoregressive image generation}} \\
Sequential AR sampling rounds & 19 & 19 & 20 \\
CFG scale & 1.5 & 1.5 & 1.6 \\
\bottomrule
\end{tabular*}
\endgroup
\end{table*}

\textbf{Alignment with DINOv2-g.}
Following REPA, we quantify local
neighborhood agreement with DINOv2-g using
CKNNA~\citep{huh2024platonic}, with higher values indicating
stronger alignment.
All comparisons use the same fixed random
subset of 10,000 ImageNet validation images.
Inner-product kernels on $\ell_2$-normalized features
define each image's $k=10$ nearest neighbors, excluding
self-matches.
The cross-representation term uses shared
neighbor pairs, while normalization uses each space's own
neighborhood graph.
We compute normalized alignment using the Platonic
Representation implementation of the unbiased Hilbert--Schmidt
independence criterion estimator.
Dashed references in
Figure~\ref{fig:ours_vs_vanilla_triptych}(b) use frozen
MoCo v3-B~\citep{Chen_2021_ICCV},
DINO v1-B~\citep{caron2021emerging}, and
MAE-L~\citep{he2022masked} features evaluated under the same protocol.

\section{Hyperparameter and More Implementation Details}
\label{sec:more_detail}
The main experiments use eight NVIDIA RTX PRO 6000
GPUs, while ablations use 4090-series GPUs.
At a global batch size of 256 on these eight GPUs, Ours-B and Ours-L
average 0.719 and 1.05 seconds per training iteration at
256$\times$256, respectively.
Under the same training setup, Ours-B averages 1.15 seconds per iteration at 512$\times$512. %
We use Internal Guidance~\citep{zhou2025guiding} when sampling from this model. %
Table~\ref{tab:implementation_training} summarizes the model
architectures, training hyperparameters, and sampling settings
for each model variant.

\section{Evaluation Details}
\label{sec:evaluation_details}
We evaluate image generation using gFID and IS, and assess image reconstruction using rFID, LPIPS, PSNR,
and SSIM.
We compute FID and IS using \texttt{torch-fidelity}.
For generation, we sample 50,000 images with balanced class
conditioning, yielding 50 images per ImageNet class, and use the
reference statistics provided by JiT~\citep{li2026back} for gFID computation.
For reconstruction, we resize and center-crop validation images to
256$\times$256 or 512$\times$512 pixels. We condition both the encoder
and the decoder on the ground-truth ImageNet class label.

\begin{itemize}
    \item \textbf{gFID}~\citep{heusel2017gans}
    measures the discrepancy between the distributions of real
    and generated images in the Inception-v3 feature space.
    It models both feature distributions as multivariate
    Gaussians and computes their Fr\'echet distance.
    Lower gFID indicates closer agreement with the reference
    distribution.

    \item \textbf{IS}~\citep{salimans2016improved}
    measures the confidence and diversity of Inception
    predictions for generated images. Specifically, it is
    computed as
    $\exp\!\left(\mathbb{E}_{x}
    [D_{\mathrm{KL}}(p(y\mid x)\,\|\,p(y))]\right)$,
    where $p(y\mid x)$ is the predicted class distribution
    for image $x$ and $p(y)$ is its marginal over generated
    images. Higher IS indicates more confident predictions
    and greater class diversity.

    \item \textbf{rFID}
    uses the same FID formulation to compare reconstructed
    images with the original validation images.
    It evaluates reconstruction quality at the distribution
    level, with lower values indicating better preservation
    of the reference feature distribution.

    \item \textbf{LPIPS}~\citep{zhang2018unreasonable}
    measures perceptual differences between original and
    reconstructed images using a pretrained VGG-16 network.
    Squared differences between normalized features are
    weighted by learned linear layers, spatially averaged,
    and summed across network layers.
    Lower LPIPS indicates greater perceptual similarity.

    \item \textbf{PSNR}
    measures pixel-level reconstruction fidelity. We map and clamp
    image intensities to $[0,1]$. For each mini-batch on each GPU,
    we compute the mean squared error (MSE) and convert it to
    $\mathrm{PSNR}=-10\log_{10}(\mathrm{MSE})$ in decibels.
    We report the unweighted mean of these PSNR values.
    Higher PSNR indicates smaller reconstruction errors.

    \item \textbf{SSIM}~\citep{wang2004image}
    measures similarity in luminance, contrast, and structure
    between original and reconstructed images.
    We use the TorchMetrics implementation with a data
    range of $1$. Higher SSIM indicates better structural
    preservation.
\end{itemize}

\section{More Qualitative Results}
\label{sec:more_qualitative_results}
Figures~\ref{fig:sample_prefix_1} and~\ref{fig:sample_prefix_2}
extend the token-group intervention analysis with additional examples
of progressive replacement using reference-encoded groups.
Figures~\ref{fig:sample_0} and~\ref{fig:sample_1} show
class-conditional ImageNet samples generated at 256$\times$256 resolution.
Additional samples at 512$\times$512 resolution are presented in
Figures~\ref{fig:sample_2} and~\ref{fig:sample_3}.

\newcommand{\samplePrefixPairedQualFigure}[2]{
    \begin{figure*}[t]
        \centering
        \includegraphics[width=\textwidth]{#1}
        \caption{
        \textbf{Additional examples of progressive replacement
        with reference token groups.}
        \textcolor{encoderblue}{Blue} and \textcolor{generationorgnge}{orange} labels denote reference-encoded and AR-sampled token groups, respectively.
        }
        \label{#2}
    \end{figure*}
}
\samplePrefixPairedQualFigure
    {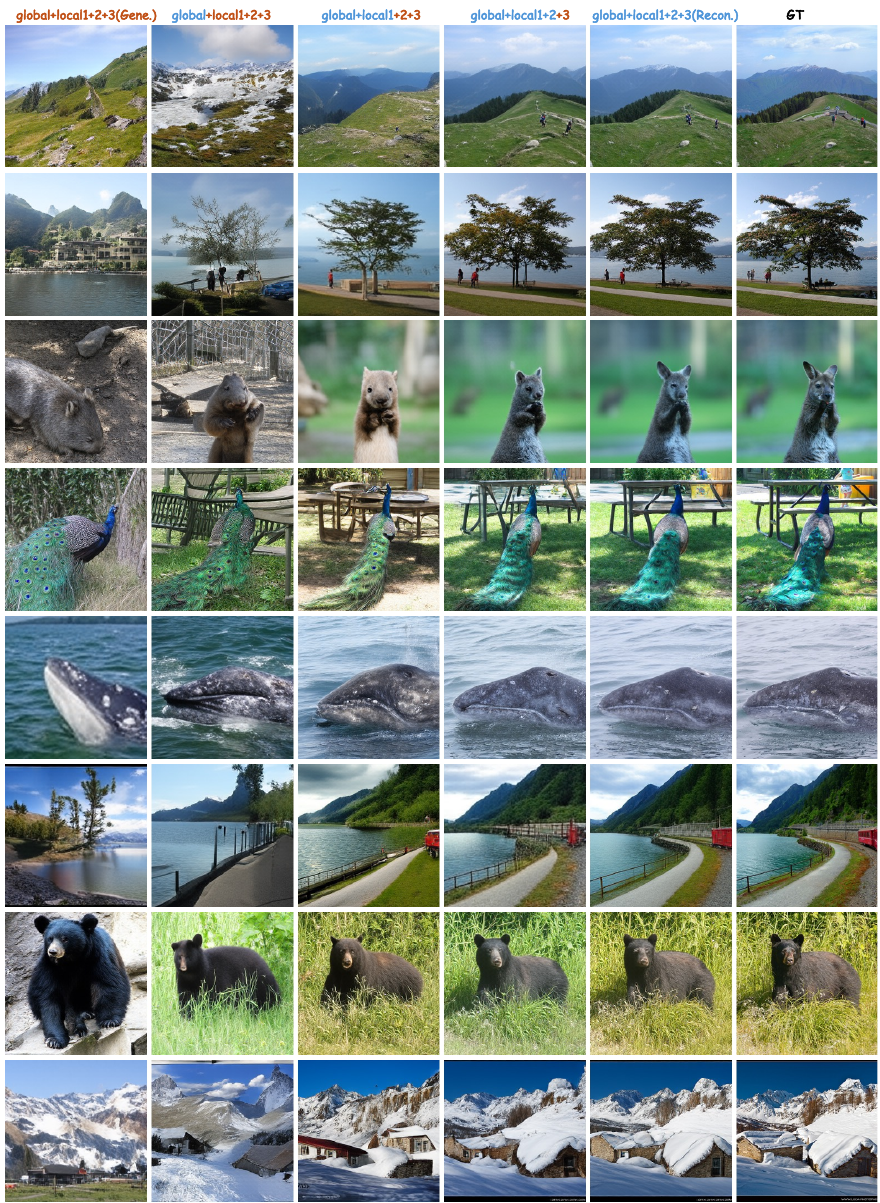}
    {fig:sample_prefix_1}
\samplePrefixPairedQualFigure
    {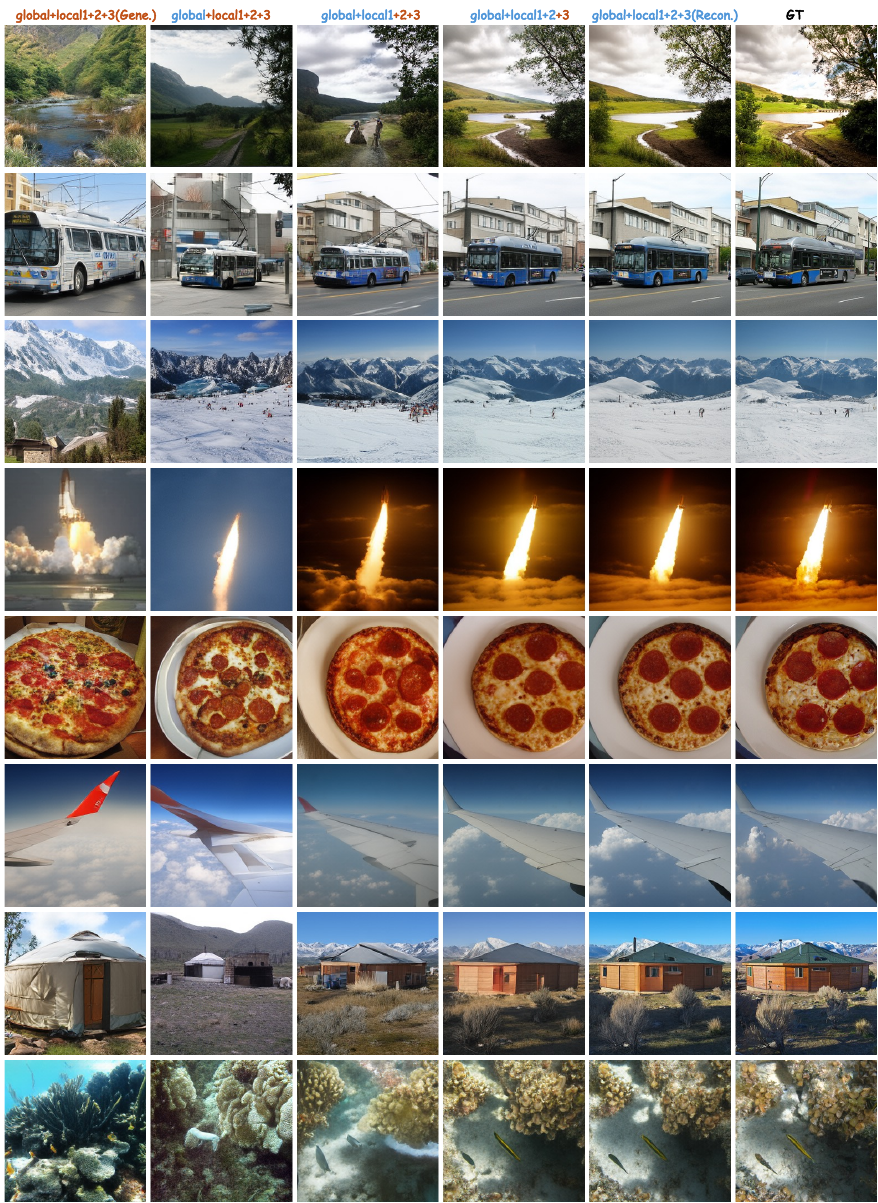}
    {fig:sample_prefix_2}
\newcommand{\sampleSmallPairedQualFigure}[2]{
    \begin{figure*}[t]
        \centering
        \includegraphics[width=.965\textwidth]{#1}
        \caption{
            \textbf{Class-conditional samples generated
            by our method on ImageNet at $256 \times 256$ resolution.}
            Each block contains 16 samples from the indicated class.
        }
        \label{#2}
    \end{figure*}
}
\sampleSmallPairedQualFigure
    {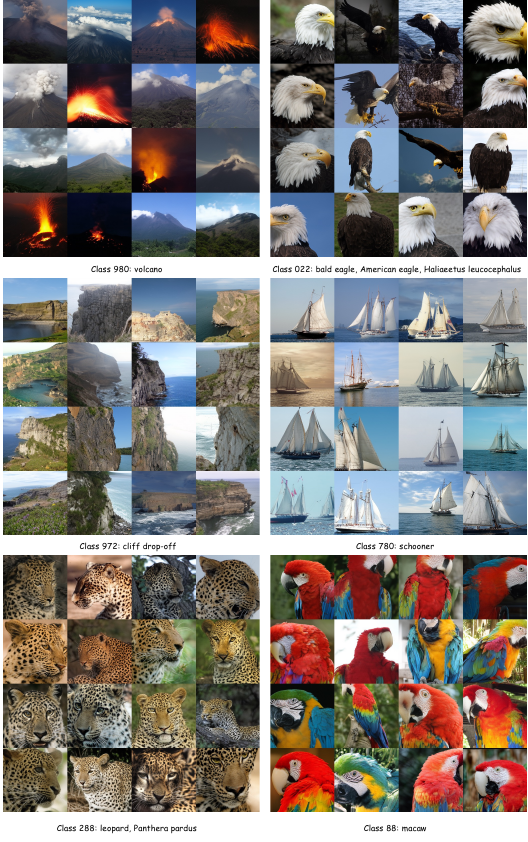}
    {fig:sample_0}
\sampleSmallPairedQualFigure
    {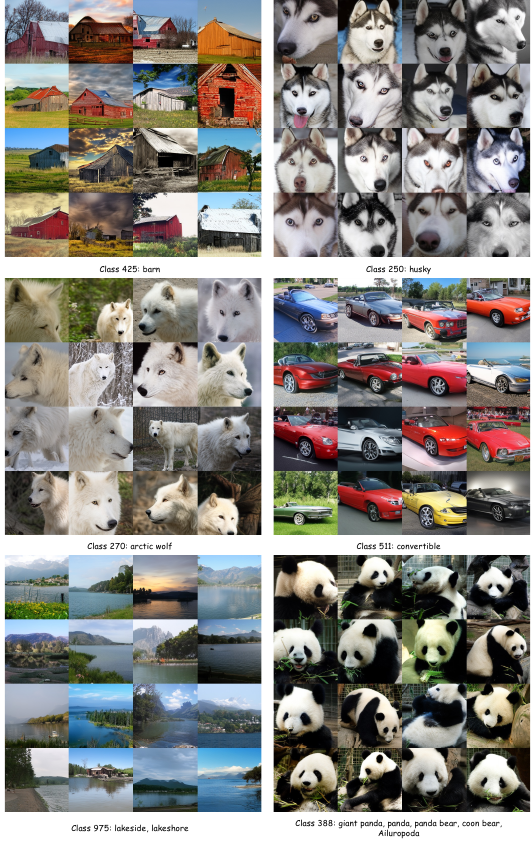}
    {fig:sample_1}

\newcommand{\sampleLargePairedQualFigure}[2]{
    \begin{figure*}[t]
        \centering
        \includegraphics[width=.965\textwidth]{#1}
        \caption{
            \textbf{Class-conditional samples generated
             by our method on ImageNet at 512$\times$512 resolution.}
            Each block contains 4 samples from the indicated class.
        }
        \label{#2}
    \end{figure*}
}
\sampleLargePairedQualFigure
    {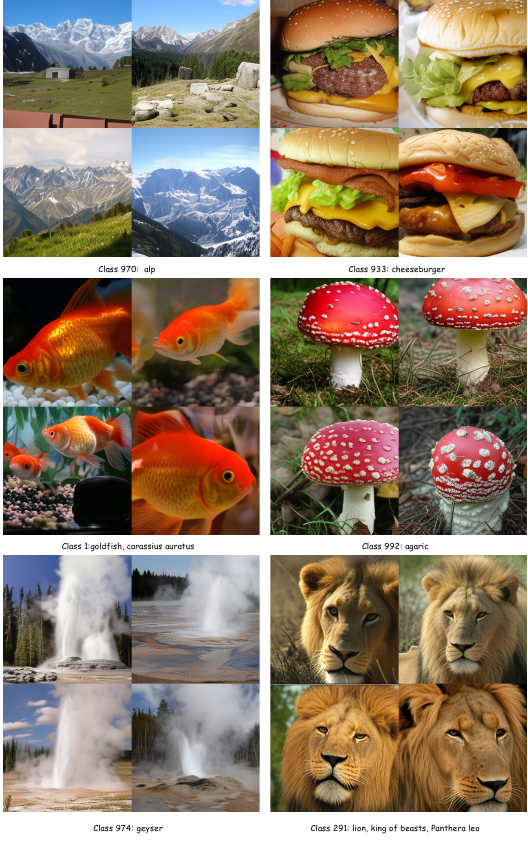}
    {fig:sample_2}
\sampleLargePairedQualFigure
    {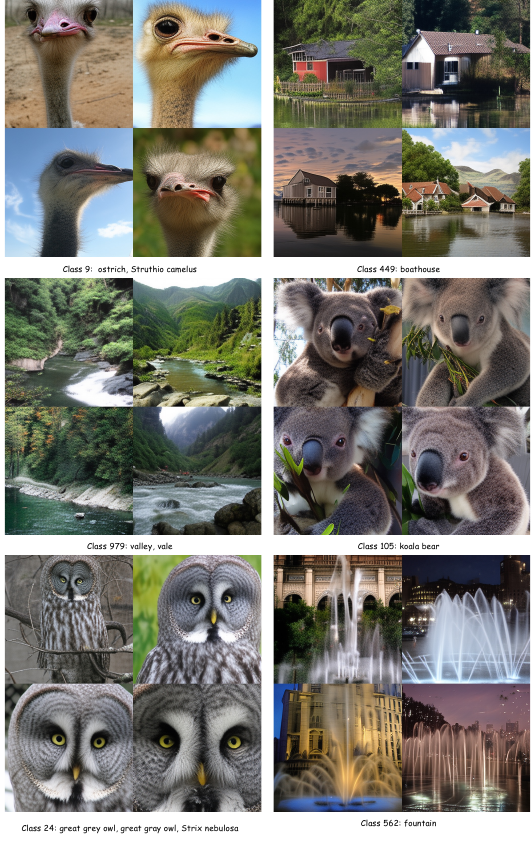}
    {fig:sample_3}
\end{document}